# Global technology-resolved mapping enables differentiated photovoltaic recycling

Xiaopeng Zeng[1,2], Weilu Sun[1], Yifei Yuan[1,3], Zaiwei Wang[1], Liqun Sun[1,*]

[1] *Shenzhen Institutes of Advanced Technology, Chinese Academy of Sciences, Shenzhen 518055, China*

[2] *School of Computer Science and Technology, Harbin Institute of Technology (Shenzhen), Shenzhen 518055, China*

[3] *Department of Geography and Resource Management, The Chinese University of Hong Kong, Hong Kong SAR, China*

* Corresponding author

E-mail: lq.sun@siat.ac.cn

## Abstract

Rapid expansion of global solar photovoltaic (PV) locks in substantial waste containing valuable metals and potential pollutants. Yet assessments assuming regional technology averages obscure differences in module composition and treatment. Here we develop a technology-resolved global asset inventory to classify five technologies across 37,545 utility-scale PV plants, and reconstruct their deployment and technological transitions from 1984 to 2025. Under early-loss assumptions, cumulative retired system waste reaches 188.5-277.4 Mt by 2050, with US$380 billion recoverable in the net-zero scenario. Precious-metal hotspots coincide with pollution risks from crystalline-silicon (c-Si), but diverge from co-occurring potential pollutants and critical minerals in thin-film modules. Although thin films represent under 1.9% of capacity, 65.0% of their retired mass falls within c-Si-dominated areas. For a fixed collection area, plant-level technology labels raise thin-film coverage from 60.6% under volume-based siting to 97.7%, sharply cutting search costs for targeted recovery of scarce and high-risk waste. From thin-film distributions, we propose 12 candidate centres worldwide to assess dedicated-line recycling feedstock. Our results show that tailoring recycling to module composition and retirement timing strengthens critical-mineral circularity and reduces pollution risks at source. This study informs differentiated global PV recycling, supporting sustainable PV expansion. The code and data are available at https://github.com/SUNNYTREE-LAB/PV_Tech_Mapping.

# Introduction

Limiting global warming to 1.5 °C and achieving net-zero emissions require a rapid transformation of energy infrastructure over the coming decades[1-3]. Utility-scale PV plants are becoming central to power-sector decarbonization and the broader energy transition[4-6]. In the International Energy Agency’s (IEA) Net Zero Emissions by 2050 Scenario, global utility-scale PV capacity is projected to reach 16 TW by 2050[7], roughly 13 times from 1.2 TW in 2025[8]. Upon retirement, these assets offer secondary supplies of silver (Ag), gold (Au) and critical minerals, such as tellurium (Te), indium (In) and gallium (Ga)[9-14], but also contain potentially hazardous lead (Pb), cadmium (Cd) and selenium (Se)[15-18]. Therefore, balancing high-value resource recovery with pollution control at source during multi-terawatt deployment is key to long-term PV sustainability[9,19-21].

Yet global PV recycling is not simply a capacity expansion for homogeneous waste. Each plant’s module technology, location and construction cohort govern its retirement schedule, elemental composition and treatment needs[12,22-26]. Crystalline-silicon (c-Si) systems concentrate Ag, Au and Pb[27,28]. By contrast, cadmium telluride (CdTe) and copper indium gallium selenide (CIGS) thin-film modules, despite their small share, pair potentially hazardous Cd and Se with technology-critical Te, In and Ga[15,18,29]. Asynchronous regional deployment and technological transitions drive strong spatiotemporal divergence in these constituents. Waste mass, recovery value and pollution risk consequently decouple, leaving thin-film assets embedded within c-Si-dominated regions[30,31]. Planning recycling solely from aggregate capacity or waste mass risks mislocated dedicated lines, mis-sized capacity and mistimed commissioning, causing cross-contamination and critical mineral loss[14,20,32,33].

Existing studies have advanced understanding through spatial mapping and material-flow modelling. Satellite-based inventories have mapped PV facilities and their spatial boundaries[34-39]; material flow analyses have estimated end-of-life material flows[14,40], quantified future waste volumes[41], and assessed regional recycling equity[42]. However, existing global inventories remain mostly recent snapshots[36,39], lacking fine-grained plant-level technology labels[37,43] and sufficiently long annual records to reconstruct construction histories and technological transitions[34,35] (Extended Data Table 1). Therefore, global recycling assessments rely on national or regional average technology mixes and uniform retirement schedules[14,30,40,42]. This aggregation obscures a fundamental unknown for PV recycling: how resource recovery and pollution control align or diverge across the globe, and how plant-level technological and cohort heterogeneity reshapes the spatial layout, capacity scaling and differentiated architecture of global recycling networks, remain systematically unresolved.

Here we develop a global framework for differentiated PV recycling that integrates technology-resolved mapping with material flow analysis (Extended Data Fig. 1). We combine multispectral satellite observations with deep learning to classify five module technologies across 37,545 utility-scale PV plants worldwide. We use this inventory to reconstruct global deployment and technological transitions from 1984 to 2025. We integrate each plant’s technology, location and cohort into multi-scenario retirement and material-flow models to project system waste, recoverable value and precious (Ag and Au), technology-critical (Te, In, and Ga) and potentially hazardous (Pb, Cd, and Se) elements through 2050. We show that Pb stocks co-locate with high-value Ag-Au zones, whereas Cd and Se diverge from Ag-Au hotspots and align closely with Te, In and Ga. Therefore, early-retiring c-Si hotspots can add PV lines to existing facilities or establish regional integrated refining hubs, sharing collection networks in overlapping areas to divert thin-film modules to dedicated lines during dismantling. For dispersed and clustered thin-film assets, we quantify how plant-level identification raises collection coverage within a fixed service area and cuts required area and search costs for a given coverage target. At the facility scale, we propose 12 candidate thin-film recycling centres worldwide to assess dedicated-line feedstock scale and duration. This study shifts the focus of global PV recycling planning from aggregate averages to plant-level technology-resolved perspective. It provides a spatial basis to guide differentiated recycling layouts and capacity allocation in the multi-terawatt PV era.

# Results

## Technology-resolved global PV inventory

We constructed an annual, technology-resolved inventory of utility-scale PV plants from 1984 to 2025 using a two-stage deep-learning framework (Methods). The inventory contains 37,545 plants and records each plant’s location, vector boundary, module technology, land area, installed capacity, land cover, and construction start and completion years. It distinguishes five module technologies: monocrystalline silicon (Mono-Si), polycrystalline silicon (Poly-Si), cadmium telluride (CdTe), copper indium gallium selenide (CIGS) and amorphous silicon (a-Si). The annual time series captures the expansion of utility-scale PV from sparse early installations to a globally distributed infrastructure stock. We retain each plant’s location, module technology and construction cohort as a common asset identity for tracking end-of-life material flows and recycling needs.

The inventory resolves plant geometry and module technology with consistently high performance across heterogeneous landscapes. PV-plant segmentation achieved 97.1% accuracy, module-technology classification achieved 91.6% accuracy, and polygon segmentation reached an intersection-over-union (IoU) score of 88.5% (Supplementary Tables 4 and 5). The extracted polygons span markedly different plant morphologies and landscape settings (Extended Data Fig. 4a). Mapped plants ranged from compact arrays in mountainous terrain to extensive desert installations with complex internal boundaries (Supplementary Figs. 5, 7 and 8). We pair each plant’s land area and estimated installed capacity with the module technology identified within its boundary[36,44,45].

By 2025, the mapped fleet represented 1,120.2 GW of cumulative capacity and occupied 15,214.7 $km^2$. Plants are concentrated in East Asia, South Asia, the Middle East, Europe and the southwestern and eastern United States (Fig. 1). China, the United States and Europe account for 47.0%, 18.0% and 10.7% of the total plant area, respectively (Extended Data Figs. 4c and 5b). Plants larger than 20 $km^2$ occur mainly in northwestern China, the southwestern United States, western India and the Middle East. Technology composition was similarly uneven across regions (Fig. 1d). Mono-Si and Poly-Si account for 72.7% and 25.4% of installed capacity, respectively, but their shares differed across regions and construction cohorts (Fig. 2a and Extended Data Fig. 5a). Mono-Si is more prevalent in recent construction cohorts in China and other rapidly expanding markets (Fig. 1c), and Poly-Si is more common in earlier cohorts and in regions with earlier large-scale deployment, including Europe (Figs. 1b and 2b). Thin-film technologies (i.e., CdTe, CIGS and a-Si) collectively represented less than 1.9% of installed capacity but are geographically concentrated (Extended Data Fig. 3). CdTe capacity is concentrated in specific markets, particularly the United States, whereas CIGS and a-Si plants are sparse globally. CIGS plants are relatively more common in western Europe and Japan. Thus, similar capacity totals can represent infrastructure stocks with substantially different technology compositions, motivating technology-resolved material-flow modelling and differentiated recycling planning.

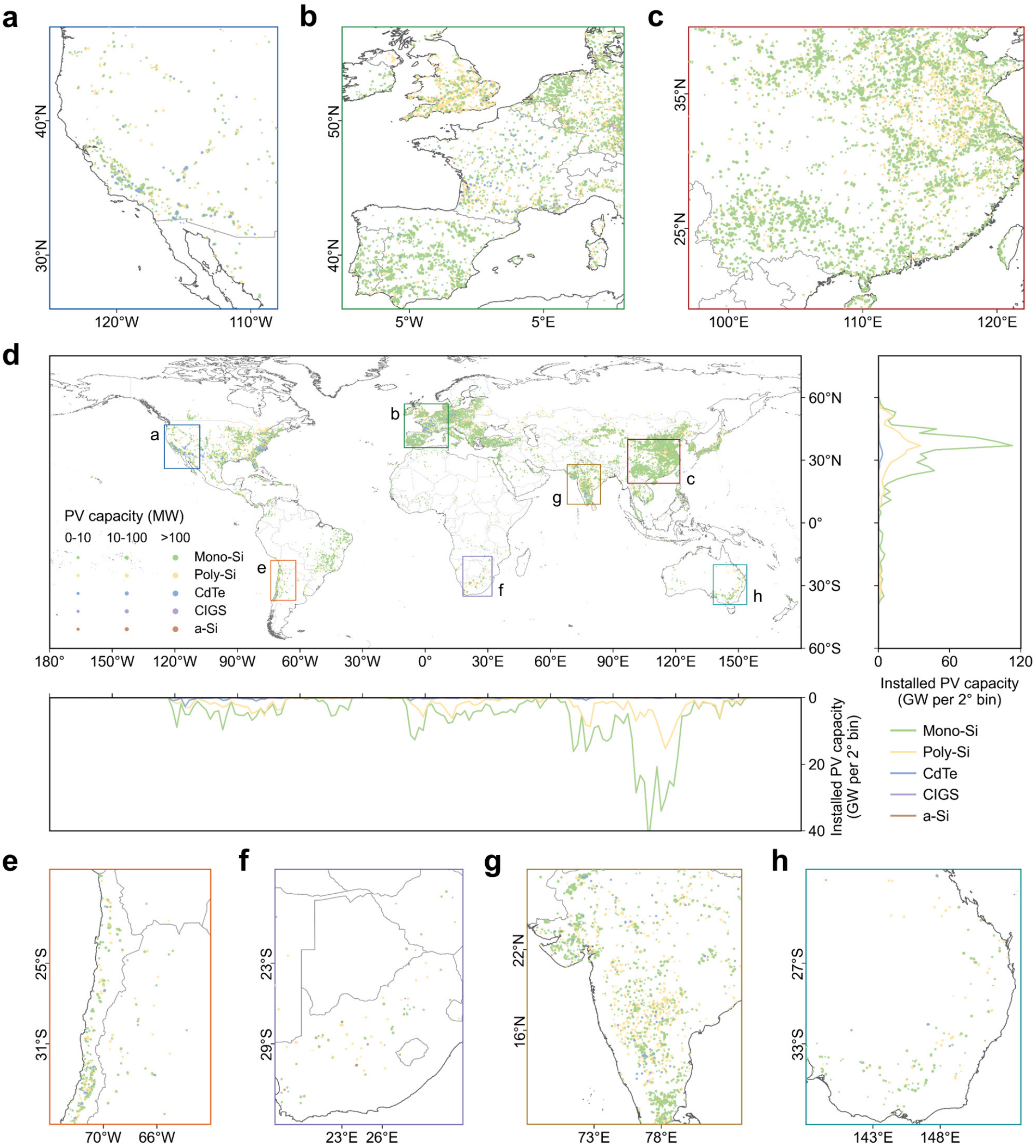

**Fig. 1 | Global distribution of module technologies across utility-scale PV power plants in 2025.** **a–c,** Regional enlargements of the western United States (**a**), western Europe (**b**) and southern China (**c**). **d,** Global distribution of mapped plants. Each point represents one plant record ($n$ = 37,545), colour denotes the assigned module technology: Mono-Si, Poly-Si, CdTe, CIGS, or a-Si. The right and lower profiles show capacity by module technology summed within 2° latitude and longitude bins, respectively (GW per 2° bin). **e–h,** Regional enlargements of Chile (**e**), South Africa (**f**), India (**g**) and eastern Australia (**h**).

## Spatial expansion and asynchronous technological transitions

Annual plant records resolved four phases of spatial expansion from 1984 to 2025 (Fig.

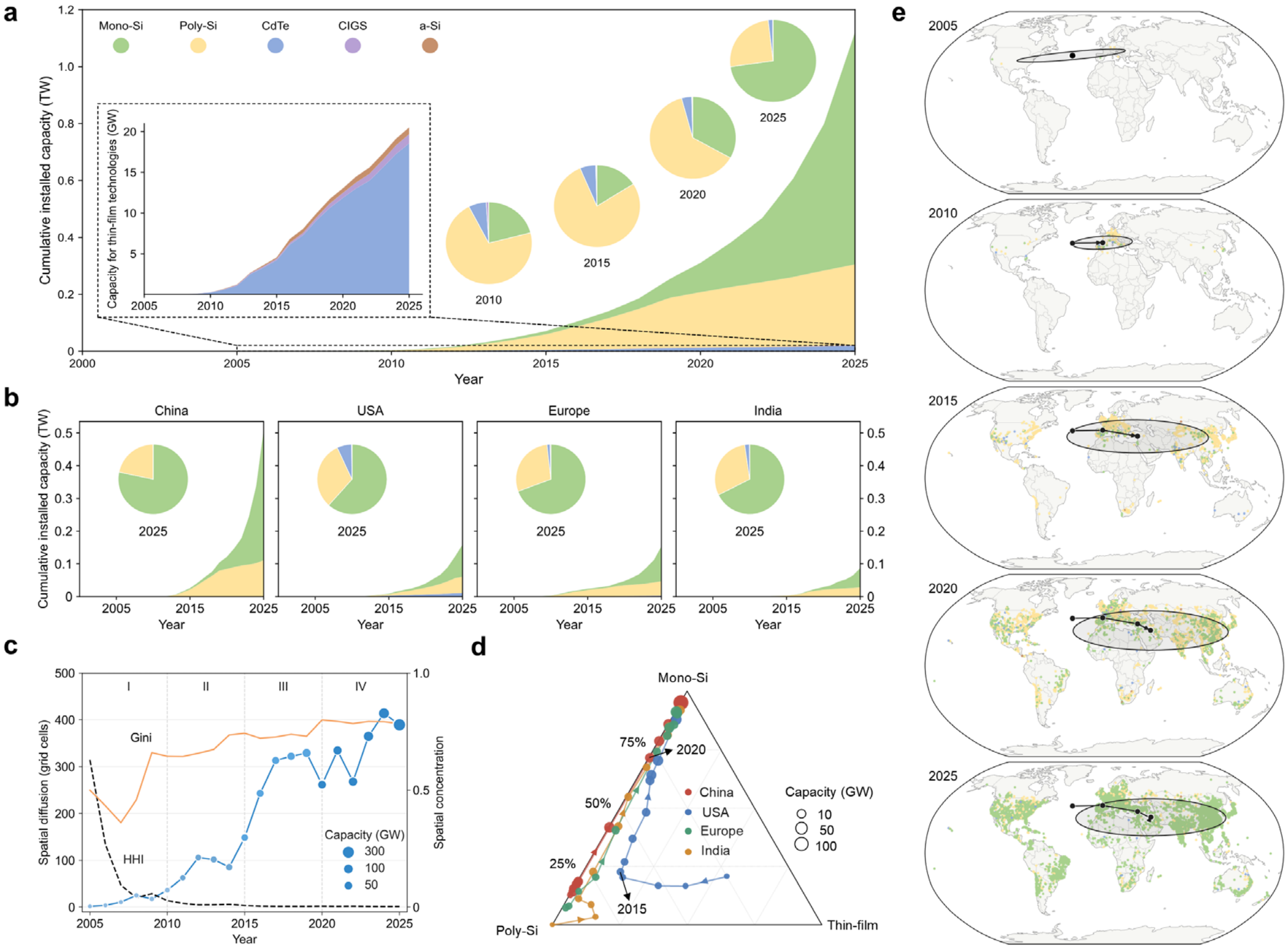

**Fig. 2 | Spatiotemporal expansion and module technology transitions in global utility-scale photovoltaics.** **a,** Global cumulative installed capacity of utility-scale PV plants from 2000 to 2025, partitioned by module technology. The 2000 baseline aggregates installations from 1984–2000. The 2005–2025 inset expands cumulative thin-film capacity (CdTe, CIGS and a-Si). **b,** Cumulative installed capacity and module technology composition in China, the United States, Europe and India; inset pies show 2025 shares. **c,** Spatial diffusion of annual PV capacity additions. The line with circles shows the effective number of $1° \times 1°$ grid cells (left axis), calculated as the reciprocal of the HHI (Supplementary Note 10). This is the number of equally contributing cells that would yield the observed spatial concentration. Circle size indicates the total PV capacity added worldwide each year (GW). On the right axis, the HHI measures spatial concentration and the Gini coefficient measures inequality among cells with positive additions. The top band marks phases I–IV: demonstration (2005–2010), early spatial diffusion (2011–2014), scale-up with concentrated leadership (2015–2019) and global diffusion with episodic re-concentration (2020–2025). **d,** Ternary trajectories of annual capacity-addition shares among Mono-Si, Poly-Si and thin-film technologies in China, the United States, Europe and India from 2011 to 2025. **e,** Snapshots for 2005, 2010, 2015, 2020 and 2025. Black markers denote capacity-weighted centroids, arrows trace their displacement, and shaded ellipses indicate the spatial dispersion of installed capacity within one standard deviation. The sequence shows an eastward shift followed by broader geographical deployment.

2c). Before 2010, deployment remained limited and was concentrated in Europe, particularly Germany and Spain. From 2010 to 2014, cumulative capacity increased from 3.3 to 71.5 GW as deployment spread beyond its early European centres. Growth accelerated further from 2015 to 2019, driven largely by growth in China while also spreading across Asia, the Middle East and other emerging markets. After 2020, annual additions increased further (Extended Data Fig. 4b), reaching 320.6 GW in 2025. At the same time, their geographical distribution became more concentrated (Extended Data Fig. 5b). Across the full period, time-slice maps and the trajectory of the capacity-weighted geographical centre of deployment together show a shift from isolated regional clusters towards a broadly distributed, but increasingly uneven, global pattern between 2005 and 2025 (Fig. 2e).

This spatial expansion was accompanied by a pronounced global transition from Poly-Si to Mono-Si, but the timing of that transition differed substantially among regions (Fig. 2a and Extended Data Fig. 5a). Thin-film technologies appeared in early cohorts, but their share of annual capacity additions declined over time. Poly-Si dominated early additions, accounting for 77.6% of the added capacity in 2015. Mono-Si became the dominant technology in annual additions from 2019 onwards (Fig. 2b). However, this transition was not synchronous. China shifted strongly towards Mono-Si in recent cohorts; the United States moved from an early fleet with a substantial CdTe contribution towards later cohorts dominated by Mono-Si; and Europe and India shifted from earlier Poly-Si dominance towards Mono-Si (Fig. 2d). Therefore, the global technological transition emerged from asynchronous regional changes rather than from a uniform replacement process.

Annual capacity estimates and module technology shares derived from the inventory were broadly consistent with statistics reported by IEA PVPS[8,46], VDMA[22], and previous estimates[14] (Supplementary Note 5). The resulting plant-level records provide the empirical basis for linking region-specific technology and age profiles to subsequent retirement waves and differentiated end-of-life management.

## Global PV waste trajectories and geographies

Future PV system waste increased nonlinearly under all three deployment scenarios. Deployment trajectories calibrated to Current Policies Scenario (CPS), the Stated Policies Scenario (STEPS) and the Net Zero Emissions by 2050 Scenario (NZE) reached 7.0, 9.8 and 16.0 TW of global utility-scale capacity in 2050, respectively[7] (Supplementary Note 6 and Supplementary Fig. 9). The Weibull-based retirement model (Methods) yielded total cumulative retired PV system waste mass of 188.5, 218.0 and 277.4 Mt under CPS, STEPS and NZE (Fig. 3a), respectively, over 2015–2050 under the early-loss assumption (Supplementary Note 7). Waste generation accelerates most strongly after 2035, as earlier cohorts retire while post-2020 installations age. PV modules and balance-of-system (BoS) components each contribute approximately half of total system waste (Extended Data Fig. 6a). Thin-film modules account for only about 0.8% of projected waste in 2050, yet generate compositionally distinct end-of-life streams containing cadmium (Cd) and selenium (Se). Thus, the technologies contributing least to total waste mass can nevertheless create distinct management requirements.

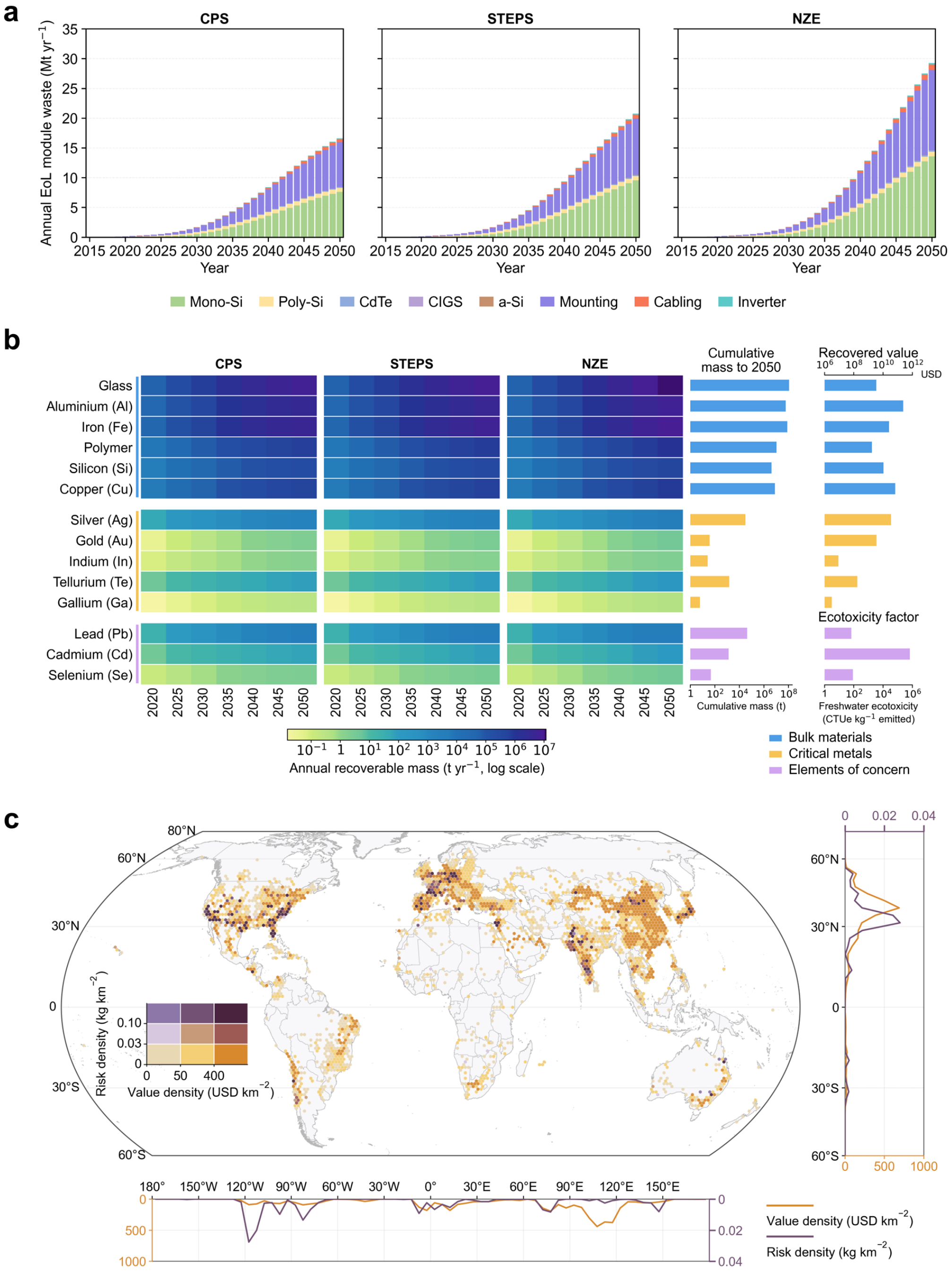

**Fig. 3 | Technology-resolved global PV end-of-life flows and material distributions.** **a,** Modelled annual end-of-life (EoL) waste from global utility-scale PV systems during 2015–2050 under the early-loss lifetime assumption for the CPS, STEPS and NZE scenarios. **b,** Material mass contained in projected EoL waste under the early-loss assumption, shown for CPS, STEPS and NZE at five-year intervals from 2020 to 2050. Right-hand bars show cumulative mass and estimated recoverable value under NZE (2010–2050). Ecotoxicity factors quantify potential effects on aquatic species per kilogram released into freshwater[47]. **c,** Bivariate map of the potential gross recovery-value density of silver (Ag) and gold (Au) and the potentially hazardous-element inventory density of cadmium (Cd) and selenium (Se) at EoL for PV plants mapped by 2025. The right and lower profiles summarize area-normalized densities in 3° latitude and 5° longitude bins, respectively.

Under the assumed recovery rates and material prices in 2025, the cumulative gross value of recoverable materials is estimated at US$380 billion under NZE by 2050. Bulk material mass and economic recovery value are dominated by different constituents. The glass, steel and aluminium constitute 41%, 29% and 22% of recoverable material mass in 2050, respectively (Fig. 3b). By contrast, silver and gold contribute little to total mass, including approximately 30 kt of silver and 37 t of gold, but form disproportionately high-value recovery streams. The geography of material recovery also only partly overlaps that of Cd- and Se-containing end-of-life streams. Recoverable value from silver and gold is densest in regions with extensive utility-scale PV deployment, whereas Cd- and Se-containing inventories follow the spatial distribution of CdTe and CIGS installations. These end-of-life streams are concentrated in the southwestern and southeastern United States, western Europe, northwestern India and central Japan (Fig. 3c). Thin-film modules account for only a small fraction of PV waste by mass, so they may be overlooked in recycling programmes. Once inadequately managed, Cd- and Se-containing modules may release these elements after breakage, uncontrolled disposal or poorly controlled recycling, posing potential risks of environmental contamination[15,31]. The partial overlap between high-value recovery opportunities and Cd- and Se-containing waste creates distinct geographical priorities for environmental safeguards[47] and value recovery[30]. Regions with concentrated materials of environmental concern may require secure collection and specialized treatment, whereas areas containing dense stocks of valuable or critical materials may be more favourable for recovery-oriented recycling infrastructure.

## Resource recovery and pollution prevention diverge geographically

Building on the compositional divergence in waste mass and value[14,27], precious metals and technology-critical elements also diverge spatially by module technology. At 2025 prices, utility-scale PV plants contain approximately US$29.2 billion in recoverable silver (Ag) and gold (Au) (Fig. 4a). Silver in c-Si modules and inverters supplies 93.2%, and inverter gold supplies the rest. Present in 99.3% of PV-containing equal-area grid cells, c-Si plants yield a widespread yet skewed Ag-Au distribution (median density, US$145 $km^{-2}$). The value density peaks at US$37,391 $km^{-2}$ in northwestern China, alongside high-value zones in northwestern India, western Europe and the southwestern United States. By contrast, three technology-critical elements in thin-film modules, i.e., tellurium (Te) in CdTe, and indium (In) and gallium (Ga) in CIGS[27], occur in only 14.1% of PV-containing cells (Fig. 4d). Thus, major markets differ sharply: China holds 45.7% of recoverable Ag-Au value but 2.8% of Te, In and Ga mass, whereas the United States holds 12.3% and 57.3%, respectively. The top 10% of cells by precious-metal value density hold 60.9% of that value, but only 40.2% of the three technology-critical

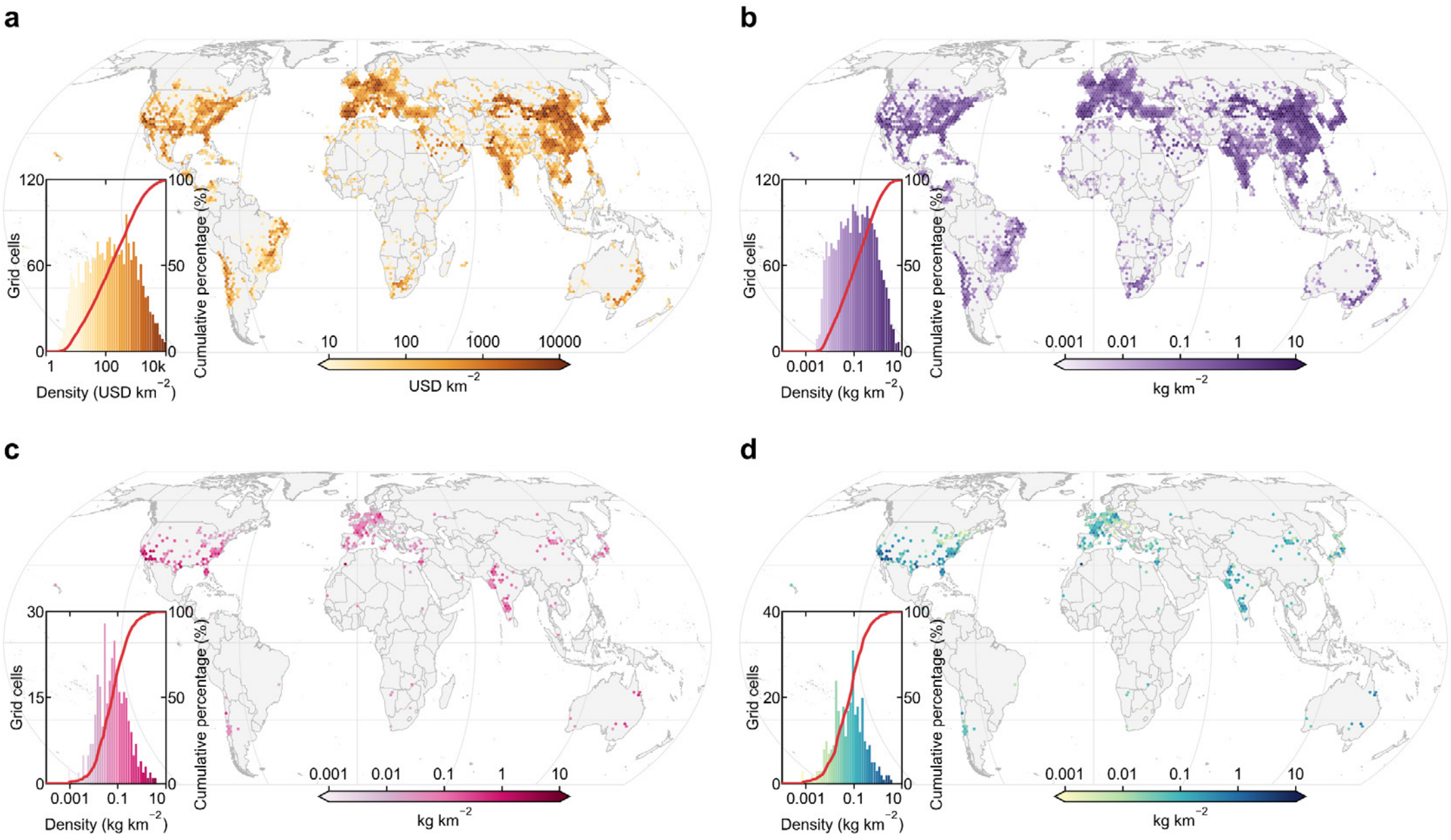

**Fig. 4 | Global distributions of recoverable value and technology-specific material inventories from global utility-scale photovoltaics in 2025.** **a,** Combined recoverable value density of silver (Ag) and gold (Au) in c-Si PV systems. The estimate includes silver from the modules and both metals from their associated inverters. **b,** Density of lead (Pb) mass in inverters and in c-Si and CdTe modules. **c,** Density of potentially hazardous elements in EoL thin-film PV modules, comprising cadmium (Cd) in CdTe modules and selenium (Se) in CIGS modules. **d,** Density of rare or critical elements in EoL thin-film PV modules, comprising tellurium (Te), indium (In) and gallium (Ga). All densities are calculated within equal-area hexagonal grid cells. In each lower-left inset, bars show the number of grid cells in each logarithmically spaced density bin. The red line shows the cumulative percentage of all cells with positive density up to each bin’s upper edge.

elements’ combined mass.

This spatial divergence determines where resource recovery aligns with pollution prevention[15,48]. Across mapped plants, c-Si modules and inverters hold 73.6% and 26.0% of lead (Pb) stocks, respectively, whereas CdTe modules contribute 0.4%. This indicates that Pb density co-locates with Ag-Au value density, both peaking in northwestern China, where Pb density reaches 18.1 kg km$^{-2}$ (Fig. 4b). By contrast, only 29.6% of these top-decile Ag-Au cells rank in the top 10% for potentially hazardous thin-film elements (i.e., Cd and Se) density, indicating a clear spatial mismatch. Sharing the same CdTe and CIGS sources, Cd and Se densities closely match Te, In and Ga densities (Fig. 4c), both peaking in the western United States (3.32 and 3.78 kg km$^{-2}$, respectively). Among these potentially hazardous thin-film elements, Cd dominates combined mass (96.4%) and spatial pattern, whereas Se concentrates in Germany and Japan. Prioritizing the top 10% of cells by Ag-Au value density thus leaves 59.5% of total Cd and Se mass outside the service area. Separately collecting thin-film modules can contain Cd and Se[30] while recovering Te from CdTe[10] and In and Ga from CIGS[49]. We then evaluate whether plant-level technology labels improve thin-film collection coverage and examine how regional retirement scales and timing shape global recycling capacity allocation.

## Technology-guided differentiated PV recycling

Global PV recycling demand will concentrate in regions entering large-scale retirement earliest, including northwestern China, the western and eastern United States, and western Europe. Under the early-loss scenario, projections from the 2025 plant inventory indicate that just 9.1% of PV-containing grid cells will generate 56.2% of cumulative system waste through 2050 (Fig. 5a). From 2030 onwards, cells reaching 10 kt of cumulative waste by 2035 represent only 16.4% of PV-containing cells (Fig. 5b), yet they will account for 69.2% of annual global system waste in 2050 (Extended Data Fig. 7a). Northwestern and northern China, northwestern India, the western United States and eastern Germany already cross this threshold in 2030. Dominated by c-Si modules and ranking in the global top 10% for recoverable Ag-Au value density, these regions are well suited for adding PV recycling lines to existing facilities[30] or building regional integrated refining hubs[12,50]. By 2050, however, 52.6% of these cells will also experience CdTe or CIGS module retirements. With plant-level technology labels, these regions can share a single collection network[51] while sorting modules by technology during dismantling[52]. Routing thin-film waste to dedicated treatment lines could prevent Cd and Se from contaminating c-Si streams[52] while recovering technology-critical elements including Te, In and Ga[10,53].

Plant-level technology identification resolves the blind spot of thin-film waste embedded within c-Si-dominated regions, substantially raising recovery coverage and sharply reducing deployment costs for dedicated hazardous-waste lines. By 2050, system waste from CdTe and CIGS plants concentrates mainly in the southern United States, western Europe and India (Fig. 5c). Although c-Si modules dominate 97.9% of PV-containing cells by cumulative retired module mass, these cells still hold 65.0% of global retired CdTe and CIGS mass (Extended Data Fig. 7b). When prioritizing 10% of PV-containing cells under equal siting costs, target thin-film mass coverage reaches 60.6% under total waste mass (TWM), 84.7% under the country-year mean technology mix (CYM) and 97.7% under plant-level technology labels (PTL) (Fig. 5d; Supplementary Note 11). Relative to TWM, incorporating plant-level technology information raises coverage by 37.1% (Fig. 5d). The two priority sets overlap by only 31.3% (Extended Data Fig. 7c), exposing severe spatial mismatch in volume-driven siting. To cover 90% of target thin-film mass, PTL reduces the required service area from 30.5% to 6.1% of PV-containing cells. Assuming uniform search costs per unit area, this lowers search expenditure by 80.2%.

Plant-level records of module technology and construction year govern process specialization for thin-film lines while reshaping assessments of capacity sizing and commissioning timing[54]. Based on the distribution and projected retirements of CdTe and CIGS plants, we propose 12 candidate recycling centres worldwide: nine prioritizing CdTe, one in Japan prioritizing CIGS, and two in western Europe and southern Africa handling both technologies (Fig. 5e). At a 75% collection rate, these service areas yield 1.1 Mt of target thin-film modules over 2026-2050, with 56.7% concentrated in the southwestern and southeastern United States. Annual feedstock in these two regions reaches at least 10 kt for 24 and 14 consecutive years, respectively (Fig. 5f). In the southwestern United States, compared with CYM estimates (Supplementary Note 12), plant-level identification raises cumulative feedstock by 6.4 kt, lifts the annual peak from 19.4 kt to 20.0 kt, and advances the peak year from 2036 to 2035. Retaining plant-level technology labels and cumulative retirements while applying the national retirement schedule for the same technology (Supplementary Note 12) lowers the peak to 19.3 kt and delays it to 2038 (Fig. 5g), risking misjudged timing and scale. Using local construction years, annual CdTe feedstock in this region reaches at least 10 kt throughout 2026-2049, but reaches 20 kt only in 2035. Under a 75% collection rate, planning should prioritize evaluating a 10 kt $yr^{-1}$ CdTe line in the southwestern United States while phasing capacity in the southeastern United States to match its later and shorter supply period. For the remaining ten service areas, technology-specific feedstock volumes can guide assessments of smaller processing lines or batched collection for cross-regional centralized treatment[51,55].

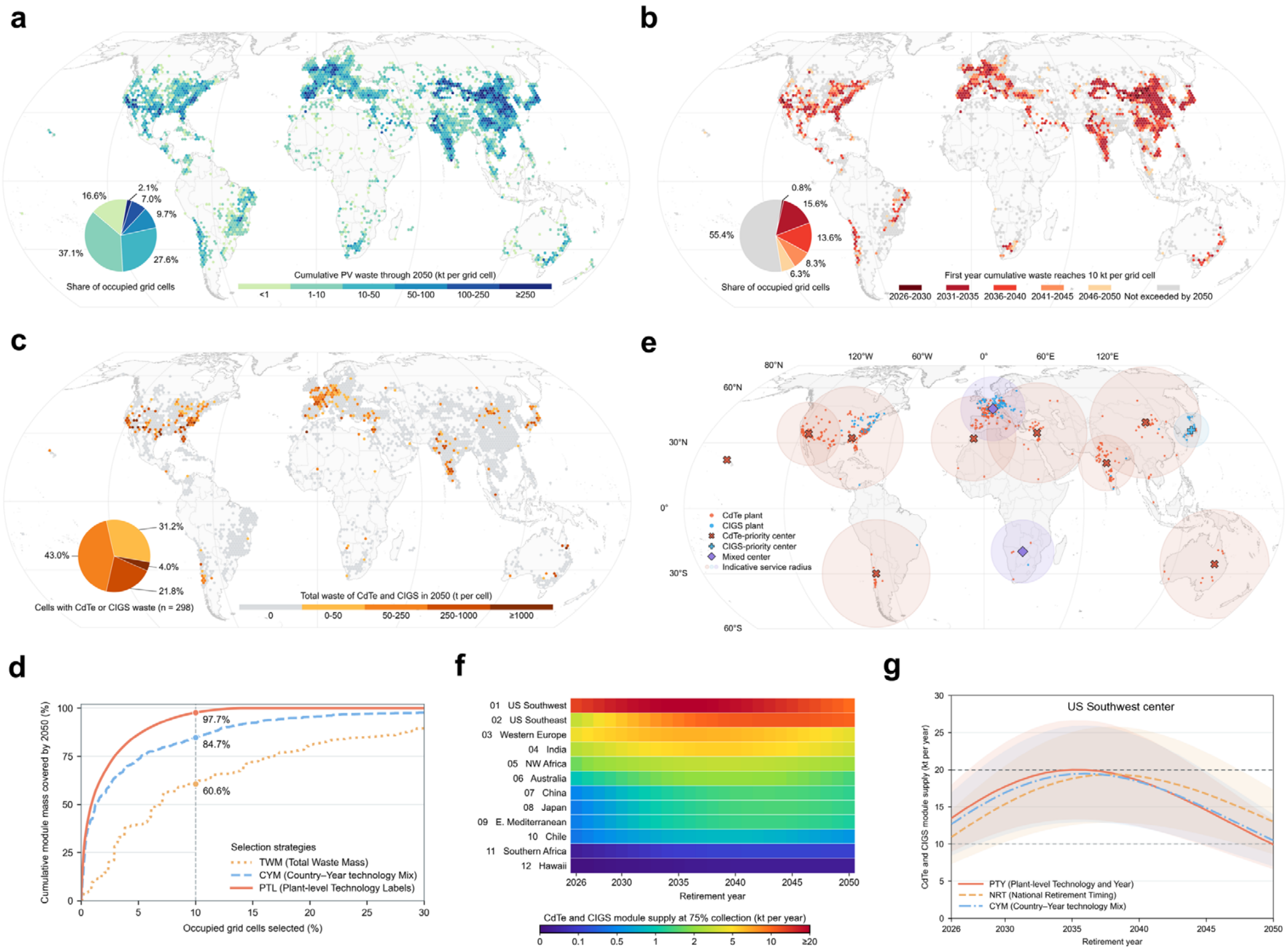

**Fig. 5 | Global distribution of PV waste projections and technology-specific recycling of retired modules.** Projections are based on utility-scale PV plants mapped by 2025 under the early-loss scenario. **a**, Cumulative end-of-life PV system waste through 2050 per equal-area hexagonal grid cell. **b**, First year in which cumulative PV waste since 2030 reaches 10 kt per cell. **c**, Annual waste generated by CdTe and CIGS plants in 2050. Insets in **a–c** show the proportions of grid cells in each category. **d**, Coverage of cumulative retired CdTe and CIGS module mass by 2050 under three collection strategies based on TWM, CYM and PTL (Supplementary Note 11). Markers indicate coverage at 10% of occupied cells. **e**, Distribution of CdTe and CIGS plants and 12 candidate recycling centres classified by technology priority. Shaded circles show the approximate service areas of the candidate recycling centres. **f**, Combined annual CdTe and CIGS module supply to each centre at 75% collection, estimated using the PTY method. **g**, Annual module supply in the US Southwest under PTY, NRT and CYM methods (Supplementary Note 12). Curves represent 75% collection, shaded bands span collection rates of 50–100%, and horizontal dashed lines indicate annual processing capacities of 10 and 20 kt.

# Discussion and conclusion

Global recycling governance for utility-scale PV cannot rely on assumptions of homogeneous capacity or aggregate waste mass. Instead, it should be guided by plant-level module technology and deployment history. Combining technology classification with material-flow tracking across 37,545 utility-scale PV plants worldwide from 1984 to 2025, we reveal strong spatial divergence between resource recovery and pollution control at end of life. High-value Ag-Au zones dominated by c-Si systems coincide closely with Pb stocks. By contrast, Cd and Se in CdTe and CIGS modules diverge from Ag-Au hotspots and co-locate with technology-critical Te, In and Ga (Fig. 4). Although thin-film modules account for less than 1.9% of 2025 capacity, 65.0% of their cumulative retired mass falls within c-Si-dominated regions. Plant-level technology labels substantially increase thin-film collection coverage within a fixed service area and correct estimated feedstock peaks and supply durations for regional dedicated lines. Therefore, utility-scale PV fleets are not interchangeable waste pools, but long-lived assets differentiated by chemical composition and construction cohort. Resolving plant-level technology identity is essential for aligning mineral circularity with pollution control.

These findings extend and qualify global PV recycling assessments based on macroscopic averages[14,40,42]. Such studies typically assume national or regional average technology mixes and uniform retirement schedules, obscuring subnational structural mismatches[30]. This bias arises from both material composition and regional market path dependence. Through widespread c-Si deployment, Ag and Pb accumulate broadly along major capacity corridors. By contrast, early market preferences for thin-film modules, including CdTe in the United States and CIGS in Germany and Japan, have produced localized elemental hotspots of markedly different mass[8,22,23]. Under volume-driven siting, surrounding large c-Si plants easily mask these thin-film clusters. Meanwhile, assessments that average across technologies also largely reflect c-Si characteristics and tend to overlook the dedicated recycling needs of thin-film modules. Where retiring CdTe and CIGS modules are concentrated, general recycling facilities should incorporate technology-specific treatment processes[12,20]. Such measures would help reduce risks of leakage and secondary contamination from potentially hazardous material streams during dismantling, transport and processing[15,16,31].

Shifting recycling planning from aggregate averages to a plant-level, technology-resolved perspective directly reshapes global facility layouts and policy timelines. In high-value c-Si hotspots crossing large-scale retirement thresholds early, the co-location of Ag-Au value and Pb stocks favours adding PV lines to existing facilities or establishing regional integrated refining hubs[12,20]. Where thin-film retirements occur within c-Si clusters, sharing collection networks and sorting modules by technology during dismantling can prevent Cd and Se from contaminating c-Si streams while enabling the recovery of Te, In and Ga[31]. Because global retirements accelerate sharply after 2035 (Fig. 5b), early-deploying regions, including China, the United States and western Europe, should establish technology traceability, dismantling sorting standards and extended producer responsibility mechanisms before 2030[19,21]. In African and Latin American markets with limited local treatment capacity, international finance, technology transfer and compliant cross-border collection cooperation could provide practical pathways towards safe recycling systems[42,56,57].

Several assumptions and boundaries define the scope of these conclusions. The inventory classifies plants into five fixed mainstream technology categories, omitting c-Si subtypes (such as P-type and N-type Mono-Si) and emerging technologies including perovskite tandems[58] and organic solar cells[59]. It also excludes distributed rooftop PV, which is spatially dispersed and follows distinct collection pathways[60,61]. Because thin-film modules account for a small share of existing fleets, classification errors can disproportionately affect local thin-film estimates. Shifts in metal prices, recovery rates and material intensity per watt will likewise alter absolute economic values. Besides, our siting and feedstock assessments focus on physical waste flows and search-area efficiency, without accounting for economic and environmental factors such as facility capital costs, road transport distances and cross-border trade policies[28,32,33]. Future work should extend long-term monitoring to technology subtypes, emerging modules and distributed assets[58], and integrate these economic and environmental factors into siting and feedstock evaluations. Linking satellite asset inventories with digital product passports could also enable dynamic traceability from operation to end-of-life treatment[21,31].

This study moves global PV recycling planning beyond aggregate averages towards plant-level, technology-resolved governance. Utility-scale PV fleets do not form a homogeneous waste stream, but represent heterogeneous assets whose resource value and pollution risk diverge spatially. Using plant-level technology labels and cohort identities to guide sorted collection and capacity allocation helps balance critical-mineral recovery with pollution prevention. As global PV capacity expands at the multi-terawatt scale, managing materials accumulated in energy infrastructure across their full life cycle can sustain power-sector decarbonization, strengthen critical-mineral circularity and reduce pollution risks at source[62,63].

# References

1 Tong, D., Zhang, Q., Zheng, Y., Caldeira, K., Shearer, C., Hong, C., Qin, Y. & Davis, S. J. Committed emissions from existing energy infrastructure jeopardize 1.5 C climate target. *Nature* **572**, 373-377 (2019).

2 Climate Change 2022: Mitigation of Climate Change: Contribution of Working Group III to the Sixth Assessment Report of the Intergovernmental Panel on Climate Change (IPCC, 2022).

3 Davis, S. J., Lewis, N. S., Shaner, M., Aggarwal, S., Arent, D., Azevedo, I. L., Benson, S. M., Bradley, T., Brouwer, J. & Chiang, Y.-M. Net-zero emissions energy systems. *Science* **360**, eaas9793 (2018).

4 Appenzeller, T. The seemingly unstoppable growth of renewable energy. *Science* **390**, 1208-1209 (2025).

5 Wang, Y., Wang, R., Tanaka, K., Ciais, P., Penuelas, J., Balkanski, Y., Sardans, J., Hauglustaine, D., Cao, J. & Chen, J. Global spatiotemporal optimization of photovoltaic and wind power to achieve the Paris Agreement targets. *Nature communications* **16**, 2127 (2025).

6 Renewables 2025 (IEA, 2025).

7 World Energy Outlook 2025 (IEA, 2025).

8 Trends in Photovoltaic Applications 2025 (IEA-PVPS, 2025).

9 Haegel, N. M., Verlinden, P., Victoria, M., Altermatt, P., Atwater, H., Barnes, T., Breyer, C., Case, C., De Wolf, S. & Deline, C. Photovoltaics at multi-terawatt scale: Waiting is not an option. *Science* **380**, 39-42 (2023).

10 End-of-Life Management: Solar Photovoltaic Panels (IRENA and IEA-PVPS, 2016).

11 The Role of Critical Minerals in Clean Energy Transitions (IEA, 2021).

12 Heath, G. A., Silverman, T. J., Kempe, M., Deceglie, M., Ravikumar, D., Remo, T., Cui, H., Sinha, P., Libby, C. & Shaw, S. Research and development priorities for silicon photovoltaic module recycling to support a circular economy. *Nature Energy* **5**, 502-510 (2020).

13 Zhang, Y., Kim, M., Wang, L., Verlinden, P. & Hallam, B. Design considerations for multi-terawatt scale manufacturing of existing and future photovoltaic technologies: challenges and opportunities related to silver, indium and bismuth consumption. *Energy & Environmental Science* **14**, 5587-5610 (2021).

14 Yuan, X., Song, Q., Liu, Y., Huang, M., Wang, Y. & Xu, Z. Role of anthropogenic mineral circularity in addressing dual challenges of resource supply and waste management in global photovoltaic development. *Nature Communications* **16**, 9068 (2025).

15 Ramos-Ruiz, A., Wilkening, J. V., Field, J. A. & Sierra-Alvarez, R. Leaching of cadmium and tellurium from cadmium telluride (CdTe) thin-film solar panels under simulated landfill conditions. *Journal of hazardous materials* **336**, 57-64 (2017).

16 Zimmermann, Y.-S., Schäffer, A., Corvini, P. F.-X. & Lenz, M. Thin-film photovoltaic cells: long-term metal (loid) leaching at their end-of-life. *Environmental science & technology* **47**, 13151-13159 (2013).

17 Human Health Risk Assessment Methods for PV, Part 2: Breakage Risks (IEA-PVPS, 2019).

18 Human Health Risk Assessment Methods for PV, Part 3: Module Disposal Risks (IEA-PVPS, 2020).

19 Walzberg, J., Carpenter, A. & Heath, G. A. Role of the social factors in success of solar photovoltaic reuse and recycle programmes. *Nature Energy* **6**, 913-924 (2021).

20 Sim, Y., Ankit, Tay, Y. B., Ravikumar, D. & Mathews, N. Open challenges and opportunities in photovoltaic recycling. *Nature Reviews Electrical Engineering* **2**, 96-109 (2025).

21 Wagner, L., Peters, I. M., Anctil, A., Davies, M., de Groot, J., Wang, L., Helmers, H., Pietzcker, R. & Goldschmidt, J. C. Actions for sustainably scalable multi-terawatt photovoltaics. *Nature Reviews Clean Technology*, 1-16 (2026).

22 International technology roadmap for PV 2023 Results (VDMA, 2023).

23 End-of-Life Management of Photovoltaic Panels: Trends in PV Module Recycling Technologies (IEA-PVPS, 2018).

24 Chowdhury, M. S., Rahman, K. S., Chowdhury, T., Nuthammachot, N., Techato, K., Akhtaruzzaman, M., Tiong, S. K., Sopian, K. & Amin, N. An overview of solar photovoltaic panels’ end-of-life material recycling. *Energy Strategy Reviews* **27**, 100431 (2020).

25 Tao, M., Fthenakis, V., Ebin, B., Steenari, B. M., Butler, E., Sinha, P., Corkish, R., Wambach, K. & Simon, E. S. Major challenges and opportunities in silicon solar module recycling. *Progress in Photovoltaics: Research and Applications* **28**, 1077-1088 (2020).

26 Santos, J. & Alonso-García, M. Projection of the photovoltaic waste in Spain until 2050. *Journal of cleaner production* **196**, 1613-1628 (2018).

27 Life Cycle Inventories and Life Cycle Assessments of Photovoltaic Systems (IEA-PVPS, 2020).

28 Deng, R., Chang, N. L., Ouyang, Z. & Chong, C. M. A techno-economic review of silicon photovoltaic module recycling. *Renewable and Sustainable Energy Reviews* **109**, 532-550 (2019).

29 Fthenakis, V. M. End-of-life management and recycling of PV modules. *Energy Policy* **28**, 1051-1058 (2000).

30 Status of PV Module Recycling in Selected IEA PVPS Task 12 Countries (IEA-PVPS, 2022).

31 Huang, B. & Long, Y. Toward traceable global systems for end-of-life photovoltaic waste. *nature communications* **17**, 1928 (2026).

32 Guo, Q. & Kluse, C. A framework of photovoltaics recycling facility location optimization. *Sustainable Production and Consumption* **23**, 105-110 (2020).

33 Mahmoudi, S., Huda, N. & Behnia, M. Environmental impacts and economic feasibility of end of life photovoltaic panels in Australia: A comprehensive assessment. *Journal of Cleaner Production* **260**, 120996 (2020).

34 Kruitwagen, L., Story, K., Friedrich, J., Byers, L., Skillman, S. & Hepburn, C. A global inventory of photovoltaic solar energy generating units. *Nature* **598**, 604-610 (2021).

35 Phillpott, M., O’Connor, J., Ferreira, A., Max, S., Kruitwagen, L. & Guzzardi, M. Solar Asset Mapper: A continuously-updated global inventory of solar energy facilities built with satellite data and machine learning. Zenodo https://zenodo.org/records/1136820 (2026).

36 Zeng, X., Sun, W., Jia, M., Xue, Z., Zhou, C. & Sun, L. Global high-resolution mapping of photovoltaic power plants from 2019 to 2025 using unsupervised index-based multi-source data fusion method. *International Journal of Applied Earth Observation and Geoinformation* **145**, 105005 (2025).

37 Li, A., Liu, L., Li, S., Cui, X., Chen, X. & Cao, X. Global photovoltaic solar panel dataset from 2019 to 2022. *Scientific Data* **12**, 637 (2025).

38 Yu, J., Wang, Z., Majumdar, A. & Rajagopal, R. DeepSolar: A machine learning framework to efficiently construct a solar deployment database in the United States. *Joule* **2**, 2605-2617 (2018).

39 Chen, Y., Zhou, J., Ge, Y. & Dong, J. Uncovering the rapid expansion of photovoltaic power plants in China from 2010 to 2022 using satellite data and deep learning. *Remote Sensing of Environment* **305**, 114100 (2024).

40 Li, C., Dong, F. & Nian, V. Global photovoltaic waste under ratcheting climate ambition: Spatio-temporal distribution and future pathways. *Resources, Conservation and Recycling* **221**, 108388 (2025).

41 Rabaia, M. K. H., Semeraro, C. & Olabi, A.-G. Modeling photovoltaics’ waste projection and waste management optimization. *Journal of Cleaner Production* **388**, 135947 (2023).

42 Wang, C., Zuo, J., Chen, X., Chang, R., Yuan, P., Feng, K., Xin, Y., Liu, X., Tian, P., Li, J., Esguerra, J. L. & Li, J. Towards an equitable future of global photovoltaic waste recycling. *Nature* (2026).

43 Tang, X., Wang, Q., Duan, H., Liu, Y., Tang, S., Yang, Q., Budiwardhana, C., Zhong, Y., Yang, J. & Chen, M. Revisiting the evolution of utility-scale photovoltaic plants in China based on panel-level mapping. *Nature Communications* (2026).

44 Song, R., Yin, F., Muller, J.-P., Povey, A. C., Swain, B., Huang, C. & Grainger, R.

G. Coal plants persist as a large barrier to the global solar energy transition. *Nature Sustainability*, 1-12 (2026).

45 Hu, Y., Jiang, H., Zhang, C., Yuan, J., Zhang, M., Yao, L., Chen, Q., Wu, J., Zhang, H. & Ma, S. Advancing solar and wind penetration in China through energy complementarity. *Nature*, 1-9 (2026).

46 Snapshot of Global PV Markets 2019 (IEA-PVPS, 2019).

47 Andreasi Bassi, S., Biganzoli, F., Ferrara, N., Amadei, A., Valente, A., Sala, S. & Ardente, F. Updated characterisation and normalisation factors for the Environmental Footprint 3.1 method. *Publications Office of the European Union: Luxembourg* **10**, 798894 (2023).

48 Nain, P. & Kumar, A. Metal dissolution from end-of-life solar photovoltaics in real landfill leachate versus synthetic solutions: One-year study. *Waste Management* **114**, 351-361 (2020).

49 Huang, Y.-F., Chiueh, P.-T. & Lo, S.-L. A feasible strategy for total recovery of metals from spent copper indium gallium selenide solar cells. *Separation and Purification Technology* **382**, 135975 (2026).

50 Advances in Photovoltaic Module Recycling: Third Update to Empirical Life Cycle Inventory Data (IEA PVPS, 2026).

51 Molano, J. C., Xing, K., Majewski, P. & Huang, B. A holistic reverse logistics planning framework for end-of-life PV panel collection system design. *Journal of environmental management* **317**, 115331 (2022).

52 PV Module Design for Recycling Guidelines (IEA PVPS, 2021).

53 Wei, X., Han, Z., Min, X., Liu, Z., Li, Q. & Xia, L. Interface-confined sulfidation metallurgy (ICSM): Sustainable recovery of high-purity Te/Cd/Sn and glass from EoL CdTe photovoltaics. *Sustainable Materials and Technologies*, e01615 (2025).

54 Weng, J., Zhang, L., Tang, J., Wang, Q. & Zhou, D. Employing spatio-temporal analysis and multi-period location to optimize waste photovoltaic recycling network. *Sustainable Energy Technologies and Assessments* **68**, 103881 (2024).

55 Solar Futures Study (Office of Energy Efficiency and Renewable Energy, U.S. Department of Energy, 2021).

56 Global E-waste Monitor 2024 (UNITAR/ITU, 2024).

57 Regional E-waste Monitor for Latin America 2022 (UNITAR/UNIDO/GEF, 2022).

58 Tian, X., Stranks, S. D. & You, F. Life cycle energy use and environmental implications of high-performance perovskite tandem solar cells. *Science advances* **6**, eabb0055 (2020).

59 Fu, J., Yang, Q., Huang, P., Chung, S., Cho, K., Kan, Z., Liu, H., Lu, X., Lang, Y. & Lai, H. Rational molecular and device design enables organic solar cells approaching 20% efficiency. *Nature Communications* **15**, 1830 (2024).

60 Zhang, Z., Qian, Z., Chen, M., Zhu, R., Zhang, F., Zhong, T., Lin, J., Ning, L., Xie, W. & Creutzig, F. Worldwide rooftop photovoltaic electricity generation may mitigate global warming. *Nature Climate Change* **15**, 393-402 (2025).

61 Joshi, S., Mittal, S., Holloway, P., Shukla, P. R., Ó Gallachóir, B. & Glynn, J. High

resolution global spatiotemporal assessment of rooftop solar photovoltaics potential for renewable electricity generation. *Nature communications* **12**, 5738 (2021).

62 Alberi, K., Peters, I. M., Verlinden, P., Philipps, S., Koike, A., Barnes, T., Berry, J., Bertoni, M., Breyer, C. & Burnham, L. Historical and future learning for the new era of multi-terawatt photovoltaics. *Nature energy* **11**, 38-46 (2026).

63 Wei, Y.-M., Liu, L.-C., Kang, J.-N., Zhang, Y., Peng, S., Liao, H., Xu, S., Zhao, L., Yan, H. & Qian, X. Navigating energy transition solutions for climate targets with minerals constraint. *Nature Climate Change* **15**, 833-841 (2025).

# Methods

## Two-stage framework for technology-level PV detection

We develop a two-stage deep-learning framework for PV segmentation and fine-grained module-technology classification (Extended Data Fig. 2). The first stage segments PV-covered areas in multispectral imagery. The second stage classifies pixels within the resulting PV masks as Mono-Si, Poly-Si, CdTe, CIGS or a-Si. We also compare the spectral responses of the five module technologies to evaluate their separability in the multispectral bands used here (Supplementary Note 1).

Sentinel-2 Level-2A and Landsat Level-2 surface-reflectance products provide the primary remote-sensing inputs. We use Sentinel-2 imagery for 2019–2025 and Landsat 4, 5, 7 and 8 imagery for 1984–2018. For each candidate plant, we buffer the input vector boundary by 50 m and define the bounding rectangle of the buffered polygon as the region of interest. We filter scenes by acquisition period and maximum cloud cover, generate median composites, and preprocess the imagery in Google Earth Engine[64]. The resulting multispectral composites provide the inputs for subsequent modelling (Supplementary Note 2).

We construct a separate dataset for each stage of the framework (Supplementary Figs. 2 and 3). For PV segmentation, we sample candidate plants from the TZ-SAM dataset[35,65], using strata defined by geographical unit and land-cover class. We manually annotate the samples at pixel level, visually verify the annotations, and divide the data into training and testing sets in a 7:3 ratio (Supplementary Table 1). We train TransUNet[66] to generate pixel-level PV probability maps. Thresholding and post-processing then convert these probability maps into binary PV masks (Supplementary Fig. 4). For module-technology classification, we compile records of plants with documented module technologies from publicly available sources (Supplementary Table 2). We retrieve the corresponding multispectral imagery, manually assign pixel-level module-technology labels within the PV masks, and divide the annotated data into training and testing sets (Supplementary Table 3). We train SpectralFormer[67] to assign one of the five module-technology classes to each pixel within a PV mask (Supplementary Fig. 4).

## Global PV mapping and validation

For global mapping, we identify candidate utility-scale PV plants using the global PV location priors and project records from the TZ-SAM dataset. Each candidate undergoes sensor-specific image preprocessing, followed by PV segmentation and module-technology classification within the resulting PV mask. We denoise and morphologically clean the raster PV masks before vectorizing them into polygons (Supplementary Note 2). To reconstruct annual maps, we process imagery in reverse chronological order from 2025 to 1984, and derive annual PV vector boundaries and module-technology classifications (Supplementary Fig. 8). For each plant, we record or derive its geographic coordinates, vector boundary, module technology, mapped area, estimated installed capacity, land cover, and inferred construction start and end years. The mapped area ($A_t$) in year $t$ is calculated after transforming the corresponding vector polygon to an equal-area coordinate reference system. Assuming that installed-capacity density remains constant within each plant over time, we estimate installed capacity in year $t$ as:

$$C_t = C_{\text{tot}} \frac{A_t}{A_{\text{tot}}} \tag{1}$$

where $C_t$ is the estimated installed capacity in year $t$, $A_{\text{tot}}$ and $C_{\text{tot}}$ are the total mapped area and total installed capacity in the most recent mapped year. The land-cover setting of each plant is assigned using the ESRI 2025 Land Cover dataset[68]. We apply Dynp[69], a dynamic-programming algorithm for change-point detection, to the annual time series of each plant to estimate its construction start and end years.

We quantitatively evaluate two primary mapping outputs: PV segmentation and module-technology classification. For PV segmentation, we stratify test samples by geographical region and land-cover setting and compare the mapped polygons with manually interpreted reference boundaries. We report overall accuracy (OA), mean intersection over union (mIoU), precision, recall and the Kappa coefficient (Supplementary Table 4). We evaluate module-technology classification using plants with independently verified technology records and report OA, average accuracy (AA) and the Kappa coefficient (Supplementary Table 5). Construction-timing estimates are visually checked using multitemporal remote-sensing imagery (Supplementary Fig. 7). We also compare annual installed-capacity estimates and module-technology shares with industry reports and published studies as external consistency checks (Supplementary Note 5).

## PV waste projection model

We construct a scenario-dependent utility-scale PV waste projection model using a Weibull retirement function[26]. Following the definitions of the IEA CPS, STEPS, and NZE scenarios[70], we use cumulative installed capacity in 2035 and 2050 as scenario-specific anchors (Supplementary Note 6). We fit a generalized logistic function[71] to the historical capacity series and scenario-specific anchors to project cumulative installed capacity ($C_y$), from 2026 to 2050:

$$C_y = C_{\min} + \frac{K - C_{\min}}{(1 + Q \cdot e^{-r(t-t_0)})^{\frac{1}{m}}} \tag{2}$$

where $C_{\min}$ and $K$ are the lower and upper capacity asymptotes, respectively; $r$ is the growth-rate parameter; $t_0$ is a time-location parameter; $Q$ is an initial-condition parameter; and $m$ controls curve shape and asymmetry.

We estimate end-of-life PV system waste using a discrete convolution model (Supplementary Notes 7 and 8). We define annual capacity additions in year $y$ as $I_y = C_y - C_{y-1}$. For the initial model year $y_0$, we set $I_{y_0} = C_{y_0}$, thereby assigning all capacity present in that year to the initial installation cohort. Each $I_y$ represents an installation cohort commissioned in year $y$. The cohort retires progressively according to the lifetime function assigned to its installation period and loss scenario. Let $a = t - y$ denote cohort age, $\alpha$ the Weibull shape parameter, $T$ the scale parameter and $L$ the imposed maximum service life (Supplementary Table 6). The cumulative fraction of an installation cohort ($G_{\mathrm{a}}$) retired by age $a$, is:

$$G_{\mathrm{a}} = \begin{cases} 1 - \exp\left[-\left(\dfrac{a}{T}\right)^{\alpha}\right], & 0 \leq a < L, \\ 1, & a \geq L. \end{cases} \tag{3}$$

We calculate cumulative retired capacity ($R_t$) by year $t$ through discrete convolution of the installation cohorts with the cumulative retirement function:

$$R_t = \sum\nolimits_{y} I_y G_{t-y} \tag{4}$$

We convert cumulative retired capacity into component- and material-level waste masses using cohort-specific weight-to-power ratios and material mass fractions. Let $w_{c,y}$ denote the weight-to-power ratio of component category $c$ in installation cohort $y$ (Supplementary Table 7), and let $f_{c,m,y}$ denote the mass fraction of material $m$ in that category and cohort (Supplementary Table 8). Cumulative total waste mass ($M_t$), and cumulative waste of material $m$ ($H_{m,t}$) by year $t$, are calculated as:

$$M_t = \sum\nolimits_{c} \sum\nolimits_{y} I_{c,y} G_{t-y} w_{c,y} \tag{5}$$

$$H_{m,t} = \sum\nolimits_{c} \sum\nolimits_{y} I_{c,y} G_{t-y} w_{c,y} f_{c,m,y} \tag{6}$$

For PV modules, $I_{c,y}$ is the annual capacity addition of the corresponding module technology. For BoS components, it is the total annual capacity addition summed across module technologies. To assess the sensitivity of the waste projections to key assumptions, we compare alternative loss scenarios and vary the module-lifetime parameters, weight-to-power ratios and material mass fractions (Supplementary Note 9).

## Spatial distribution of valuable and hazardous materials

We combine the global utility-scale PV plant inventory with the PV waste-projection model to allocate technology-specific end-of-life material quantities to spatial grid cells for each year. We use these allocations to map potential recoverable value and material mass density. We map three material groups separately: precious metals (silver and gold), technology-critical elements (tellurium, indium and gallium), and potentially hazardous elements (cadmium and selenium)[18]. For each plant, we transform a representative point to the Equal Earth equal-area projection[72], and assign it to a regular hexagonal grid with an edge length of 85 km. Each complete grid cell covers approximately 18,771 $km^2$. We then aggregate the total end-of-life mass of each material within each grid cell. Building on equation (6), we calculate the potential recoverable value ($V_{h,m,t}$) of material $m$ in grid cell $h$:

$$V_{h,m,t} = H_{h,m,t} \cdot R_m \cdot P_m \tag{7}$$

where $H_{h,m,t}$ denotes the total mass of material $m$ in end-of-life waste assigned to cell $h$ by year $t$. $R_m$ is the assumed recovery rate of material $m$ (Supplementary Table 9), and $P_m$ is its average market price in 2025 (Supplementary Table 10).

We divide the total recoverable value in each grid cell by its area to obtain potential recoverable-value density. For technology-critical elements, we calculate recoverable mass density by dividing the recoverable mass of each element by the area of the corresponding grid cell. For cadmium and selenium, we calculate end-of-life mass density at the modelled locations of waste generation. We use a bivariate map to show the spatial co-occurrence of potential recoverable-value density and combined cadmium- and selenium-containing hazardous material density (Fig. 3c). Individual material layers are shown in Extended Data Fig. 7.

## Selection of priority areas for CdTe and CIGS module collection

We evaluate whether identifying module technology at individual PV plants changes which areas are selected for collecting retired CdTe and CIGS modules (Supplementary Note 11). We assign all 37,545 plants mapped by 2025 to the Equal Earth hexagonal grid described above (85 km edge length), yielding 2,330 occupied cells. We assign each plant’s installed capacity to its construction start year and accumulate modelled retirements from that cohort through the end of 2050 under the early-loss scenario. Following equation (5), the cumulative mass of component $c$ retired by 2050 at plant $i$ is:

$$M_{i,c,2050} = C_{\text{tot},i} \, w_{c,y_i} \, G_{2050-y_i}, \tag{8}$$

where $C_{\text{tot},i}$ is the plant’s installed capacity, $y_i$ is its construction start year and $w_{c,y_i}$ is the cohort-specific weight-to-power ratio for a component present at the plant. We obtain the cumulative retirement fraction $G_{2050-y_i}$ by summing annual retirement probabilities, starting with the year after construction. We sum retired module and BoS masses to obtain total waste mass $M_i$. The contribution from CdTe and CIGS modules gives the target mass $F_i$.

For each mass $X$ ($M$ or $F$), we sum the plant-level estimates within each group $g$ of plants sharing a country and construction start year. Each plant receives a share of this total proportional to its installed capacity,

$$\hat{X}_i = \frac{C_{\mathrm{tot},i}}{\sum_{j \in g} C_{\mathrm{tot},j}} \sum_{j \in g} X_j, \; i \in g. \tag{9}$$

The three strategies rank cells by the sum within each cell of redistributed total waste mass ($\hat{M}_i$), redistributed target mass ($\hat{F}_i$) or target mass derived from plant labels ($F_i$). For each strategy $s$, let $S_{s,k}$ contain its $k$ highest-ranked cells. We evaluate all strategies using the same cell-level target mass, $F_h = \sum_{i \in h} F_i$. The percentage of global target mass covered is

$$\eta_{s,k} = \frac{\sum_{h \in S_{s,k}} F_h}{\sum_h F_h} \times 100\%. \tag{10}$$

## Siting of candidate recycling centres for CdTe and CIGS modules

We develop a waste-mass-weighted spatial optimization method to identify regional centres of recycling demand for CdTe and CIGS PV waste worldwide. The aim is to limit releases of cadmium (Cd) from CdTe modules and selenium (Se) from CIGS modules while recovering the technology-critical elements tellurium (Te) and indium (In), respectively. We weight each plant by the cumulative mass $M_i$ of PV equipment projected to retire by the end of 2050 under the early-loss scenario. Summing the component masses in equation (8) gives

$$M_i = C_{\mathrm{tot},i} G_{2050-y_i} \sum_{c \in \mathcal{C}_i} w_{c,y_i}. \tag{11}$$

Here $C_{\mathrm{tot},i}$ is the plant’s installed capacity in the 2025 inventory, $y_i$ is its construction start year and $G_{2050-y_i}$ is the cumulative fraction of that cohort retired by the end of 2050. We sum the cohort-specific weight-to-power ratios $w_{c,y_i}$ over the plant’s components $\mathcal{C}_i$, including modules of the mapped technology, mounting structures, inverters and cables.

We locate $K$ centres jointly for both technologies, with $K = 12$ in this analysis. We initialize up to three centres near local peaks in waste mass per unit area, at least 450 km apart. Weighted farthest-first selection[73] adds the remaining centres, favouring plants with more projected waste and greater distance from the nearest selected centre. Using Equal Earth coordinates for plants $\mathbf{x}_i$ and centres $\boldsymbol{\mu}_j$, we minimize the mass-weighted sum of squared distances from each plant to its nearest centre[74],

$$J = \sum_i M_i \min_{1 \le j \le K} \| \mathbf{x}_i - \boldsymbol{\mu}_j \|_2^2. \tag{12}$$

At each iteration, we assign plants to their nearest centre. For the set $S_j$ assigned to centre $j$, the updated position is the mass-weighted centroid,

$$\boldsymbol{\mu}_j = \frac{\sum_{i \in S_j} M_i \mathbf{x}_i}{\sum_{i \in S_j} M_i}. \tag{13}$$

Iteration stops when the largest centre displacement is at most 1 km, with a limit of 80 iterations. The final assignments define the catchments. We classify each centre by the share of its catchment’s waste mass from CIGS plants. Shares below 8% indicate CdTe priority, shares from 8% to below 30% indicate a mixed centre, and shares of 30% or more indicate CIGS priority.

# Data availability

The technology-resolved global inventory of utility-scale PV plants developed in this study, covering 1984–2025, is available via Zenodo at https://zenodo.org/records/21901922. The global inventory of solar PV energy generating units utilized as basic data in this study is available from the TransitionZero Solar Asset Mapper (https://www.transitionzero.org/products/solar-asset-mapper/download). The Sentinel-2 surface reflectance data are available from the Copernicus Data Space Ecosystem (https://dataspace.copernicus.eu) and the Google Earth Engine (GEE) data catalogue (https://developers.google.com/earth-engine/datasets/catalog/sentinel-2). The atmospherically corrected surface reflectance data from Landsat 4, 5, 7 and 8 are available from the US Geological Survey (https://www.usgs.gov/landsat-missions) and the GEE data catalogue (https://developers.google.com/earth-engine/datasets/catalog/landsat). The global land-cover dataset at 10-m resolution is available from the Esri Living Atlas of the World (https://livingatlas.arcgis.com/landcover/).

# Code availability

The code used in this study is publicly available on Github at https://github.com/SUNNYTREE-LAB/PV_Tech_Mapping and on Zenodo at https://zenodo.org/records/21903668.

# References

18 Human Health Risk Assessment Methods for PV, Part 3: Module Disposal Risks (IEA-PVPS, 2020).

26 Santos, J. & Alonso-García, M. Projection of the photovoltaic waste in Spain until 2050. *Journal of cleaner production* **196**, 1613-1628 (2018).

35 Phillpott, M., O’Connor, J., Ferreira, A., Max, S., Kruitwagen, L. & Guzzardi, M. Solar Asset Mapper: A continuously-updated global inventory of solar energy facilities built with satellite data and machine learning. Zenodo https://zenodo.org/records/1136820 (2026).

64 Gorelick, N., Hancher, M., Dixon, M., Ilyushchenko, S., Thau, D. & Moore, R. Google Earth Engine: Planetary-scale geospatial analysis for everyone. *Remote sensing of Environment* **202**, 18-27 (2017).

65 TransitionZero. *Solar Asset Mapper*, <https://www.transitionzero.org/products/solar-asset-mapper> (2026).

66 Chen, J., Mei, J., Li, X., Lu, Y., Yu, Q., Wei, Q., Luo, X., Xie, Y., Adeli, E. & Wang, Y. TransUNet: Rethinking the U-Net architecture design for medical image segmentation through the lens of transformers. *Medical Image Analysis* **97**, 103280 (2024).

67 Hong, D., Han, Z., Yao, J., Gao, L., Zhang, B., Plaza, A. & Chanussot, J. SpectralFormer: Rethinking hyperspectral image classification with transformers. *IEEE Transactions on Geoscience and Remote Sensing* **60**, 1-15 (2021).

68 Observatory, E. I. Sentinel-2 10m Land Use/Land Cover Time Series: 2025. ArcGIS Living Atlas of the World https://livingatlas.arcgis.com/landcover/ (2026).

69 Truong, C., Oudre, L. & Vayatis, N. Selective review of offline change point detection methods. *Signal processing* **167**, 107299 (2020).

70 Global Energy and Climate Model (IEA, 2025).

71 Tsoularis, A. & Wallace, J. Analysis of logistic growth models. *Mathematical biosciences* **179**, 21-55 (2002).

72 Šavrič, B., Patterson, T. & Jenny, B. The equal earth map projection. *International Journal of Geographical Information Science* **33**, 454-465 (2019).

73 Gonzalez, T. F. Clustering to minimize the maximum intercluster distance. *Theoretical computer science* **38**, 293-306 (1985).

74 Lloyd, S. Least squares quantization in PCM. *IEEE transactions on information theory* **28**, 129-137 (1982).

# Acknowledgements

This work was supported by the National Natural Science Foundation of China (grant nos. 42371309 and 42201322).

# Author Contributions

X.Z. and L.S. conceived the study. X.Z. performed the analysis and wrote the first version of the manuscript. X.Z. and W.S. designed the deep learning pipeline, performed the experiments, collected the data and developed the global PV inventory. X.Z., W.S., Y.Y., Z.W. and L.S. contributed to the development of the analytical framework and conducted additional analysis. L.S. supervised the study and acquired funding. All authors reviewed and edited the manuscript and approved the final version.

# Competing interests

The authors declare no competing interests.

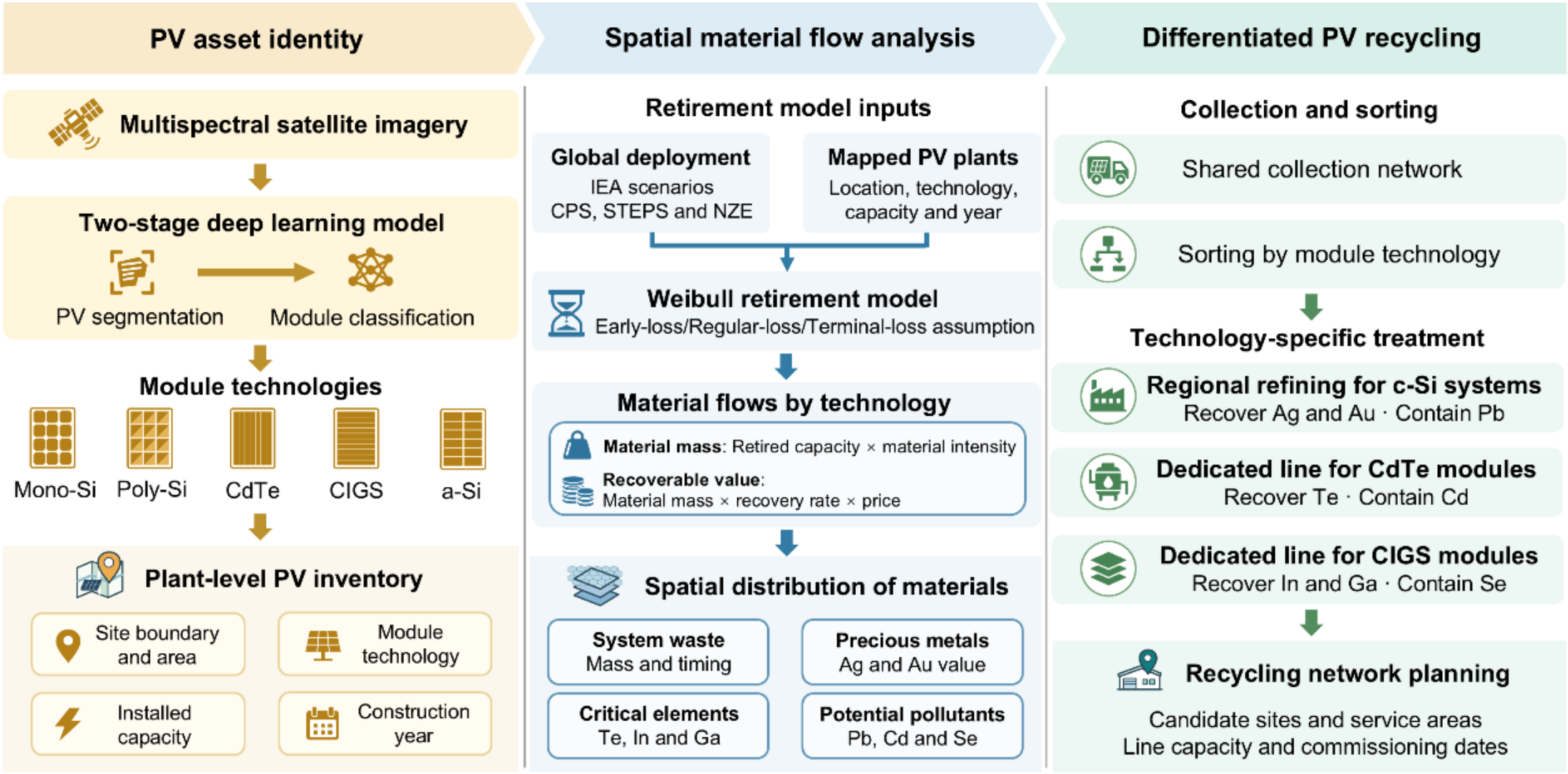

**Extended Data Fig. 1 | The global framework for differentiated PV recycling.** The two-stage deep learning model extracts plant boundaries and identifies five PV module technologies from multispectral satellite imagery. Integrating this plant-level inventory with global deployment scenarios enables Weibull-based projections of PV retirements. By linking projected retirements to technology-specific material composition, spatial material flow analysis reveals where resource recovery and pollution prevention priorities converge or diverge. These spatial and temporal patterns guide the design of shared collection networks, technology-specific treatment pathways and the siting, sizing and commissioning of recycling facilities.

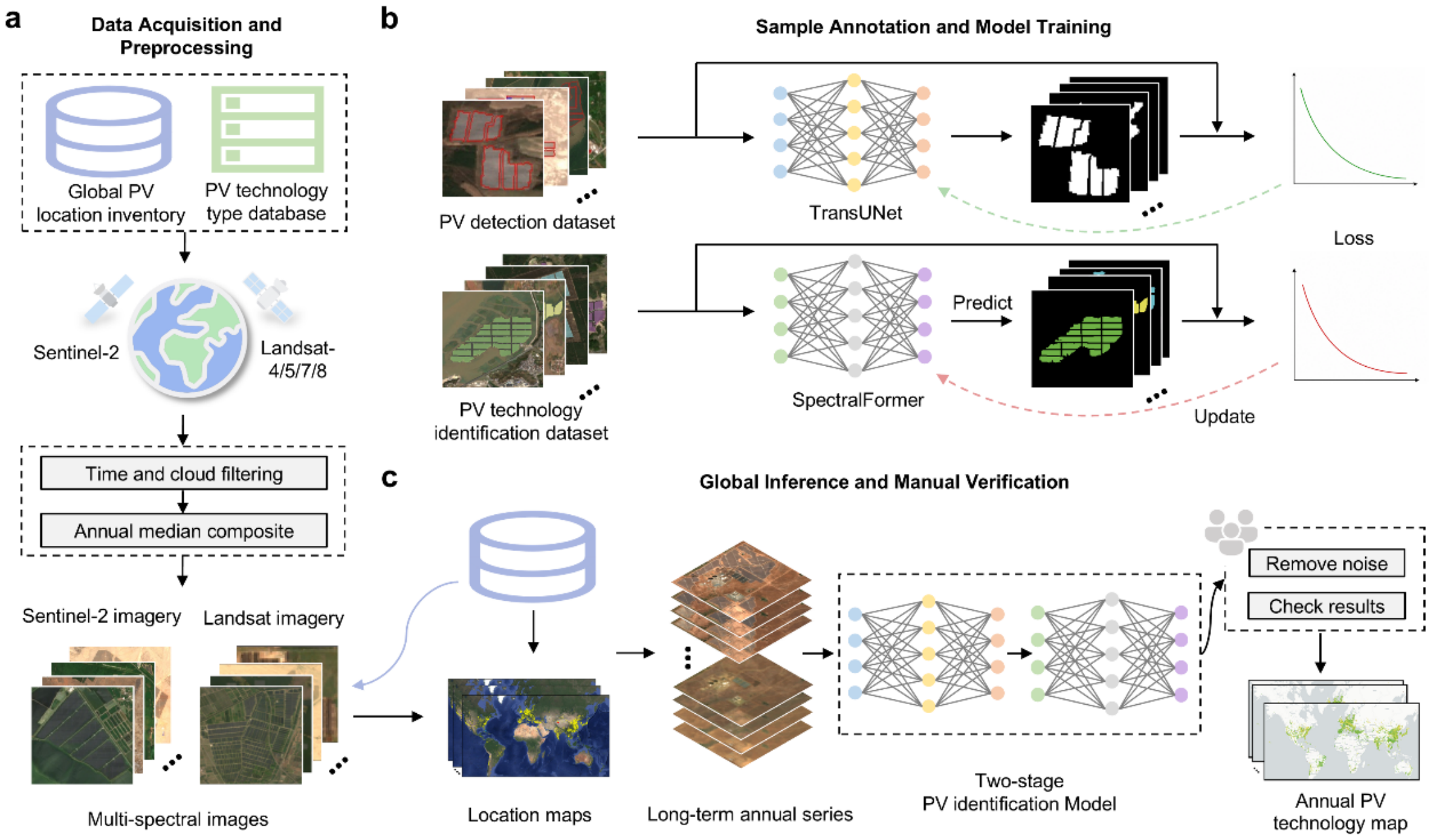

**Extended Data Fig. 2 | The overall framework for technology-resolved mapping of utility-scale PV plants.** **a,** Data selection, acquisition and preprocessing of multispectral satellite imagery for candidate utility-scale PV plants. **b,** Construction of labelled samples and training of TransUNet for PV segmentation and SpectralFormer for classifying pixels within PV masks as Mono-Si, Poly-Si, CdTe, CIGS or a-Si. **c,** Annual inference across candidate sites worldwide, followed by polygon post-processing and manual verification, yields a technology-resolved inventory of 37,545 mapped utility-scale PV plants spanning 1984–2025.

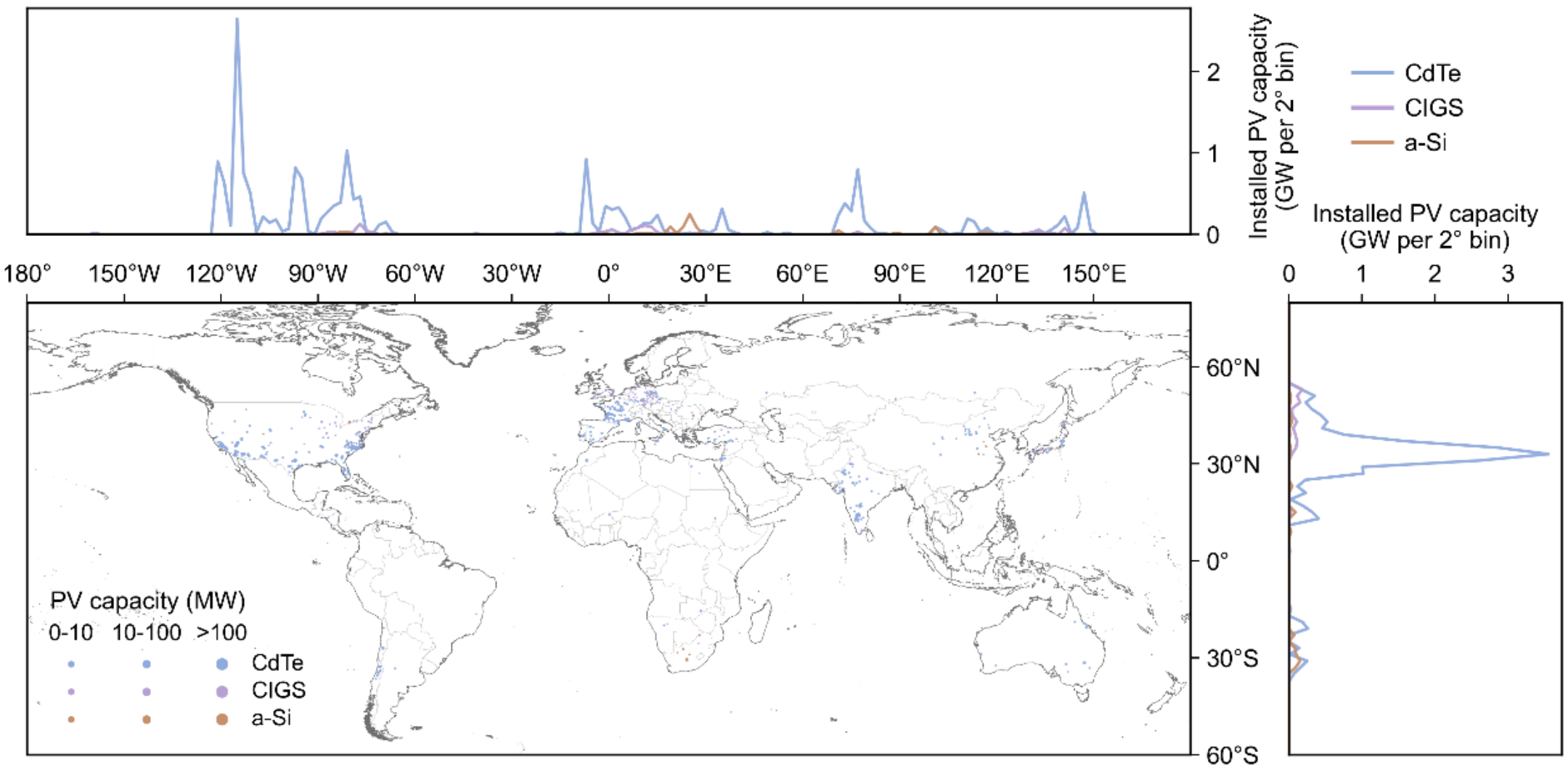

**Extended Data Fig. 3 | Global distribution of thin-film PV technologies in 2025.** Each point represents a mapped utility-scale PV plant, with colour indicating the assigned module technology: CdTe, CIGS or a-Si. The marginal profiles on the right and top show technology-specific installed capacity aggregated within 2° latitude and longitude bins, respectively (GW per 2° bin).

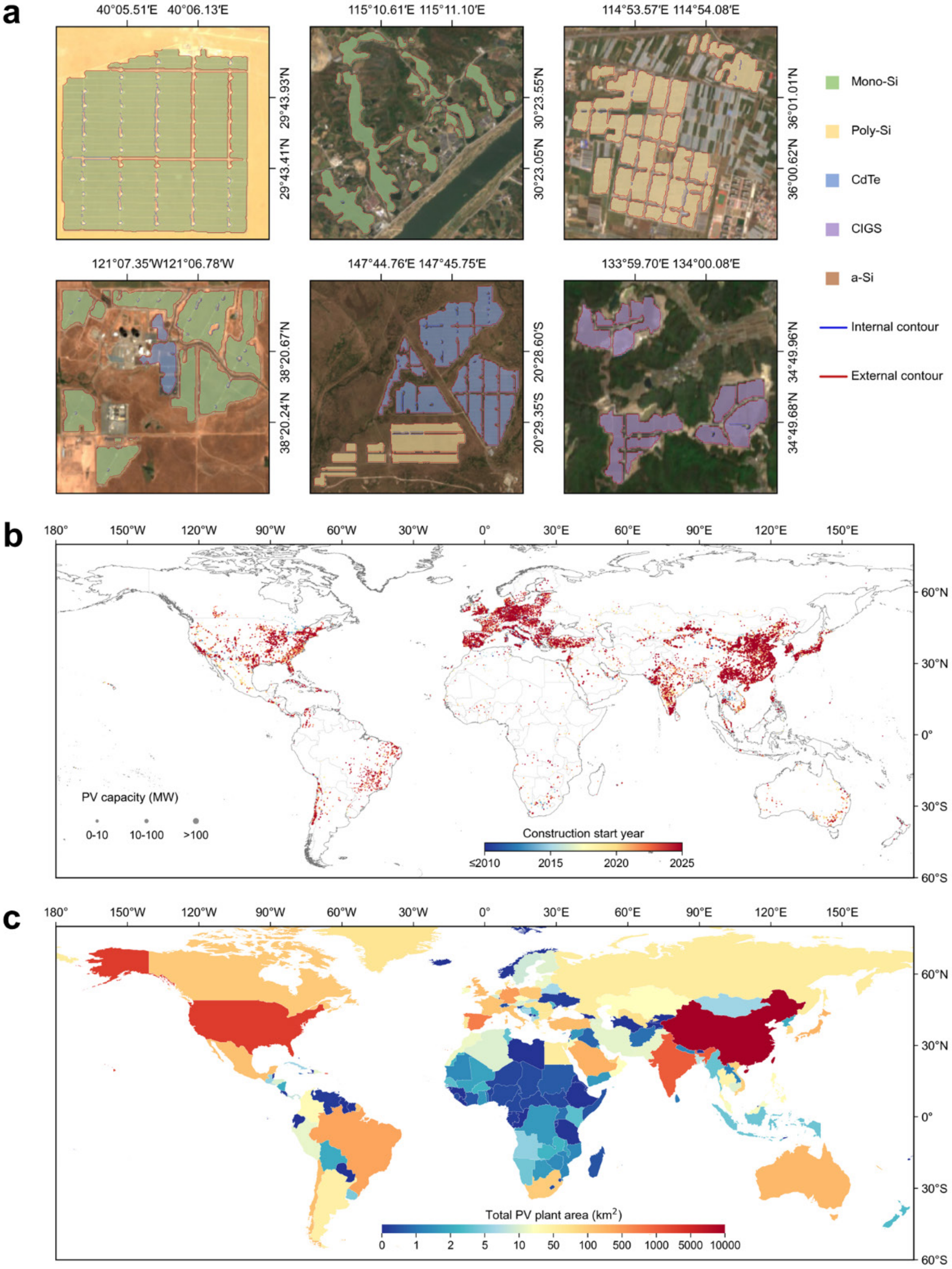

**Extended Data Fig. 4 | Module-technology classification and utility-scale PV deployment patterns.** **a,** Representative classification results on Sentinel-2 or Landsat true-colour composite imagery. Coloured masks indicate assigned module technologies, and outlines show the predicted external and internal boundaries of each PV plant. **b,** Distribution of inferred construction years across the mapped utility-scale PV inventory. Most inferred dates fall after 2020. **c,** Country-level heat map of total mapped utility-scale PV-plant area.

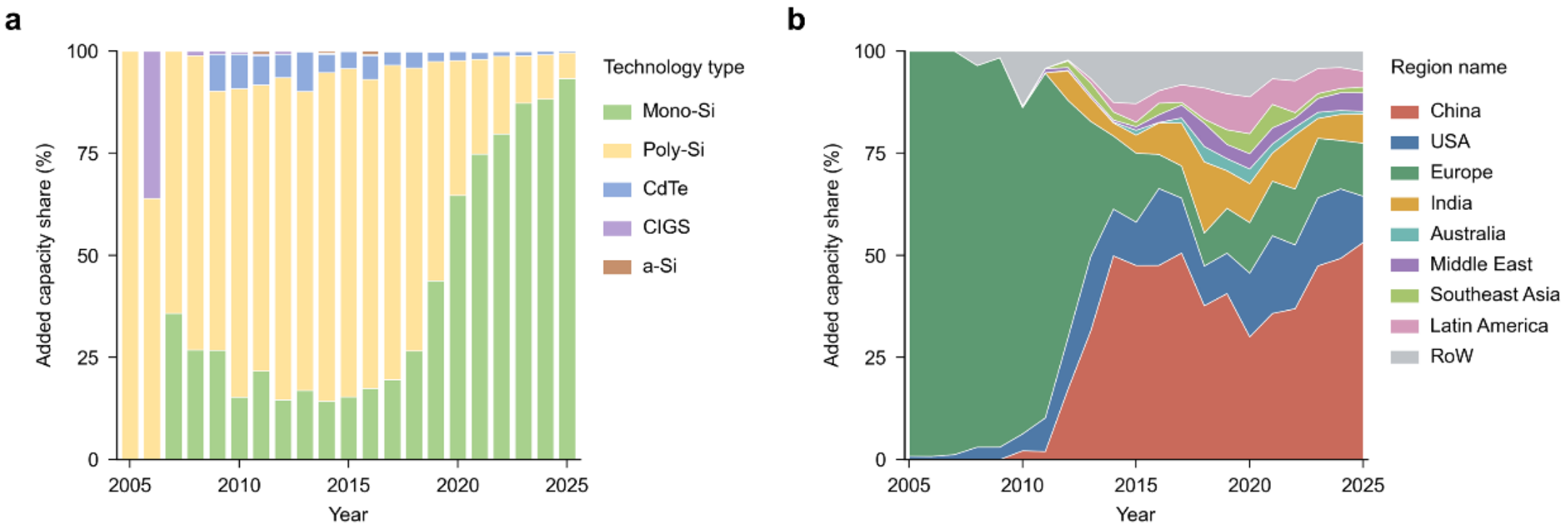

**Extended Data Fig. 5 | Module-technology and regional shares of annual utility-scale PV additions. a,** Shares of annual global utility-scale PV capacity additions by module technology from 2005 to 2025. **b,** Shares of the same annual capacity additions by deployment region. RoW stands for “Rest of World”. For each year, shares are calculated relative to the total global utility-scale PV capacity added in that year.

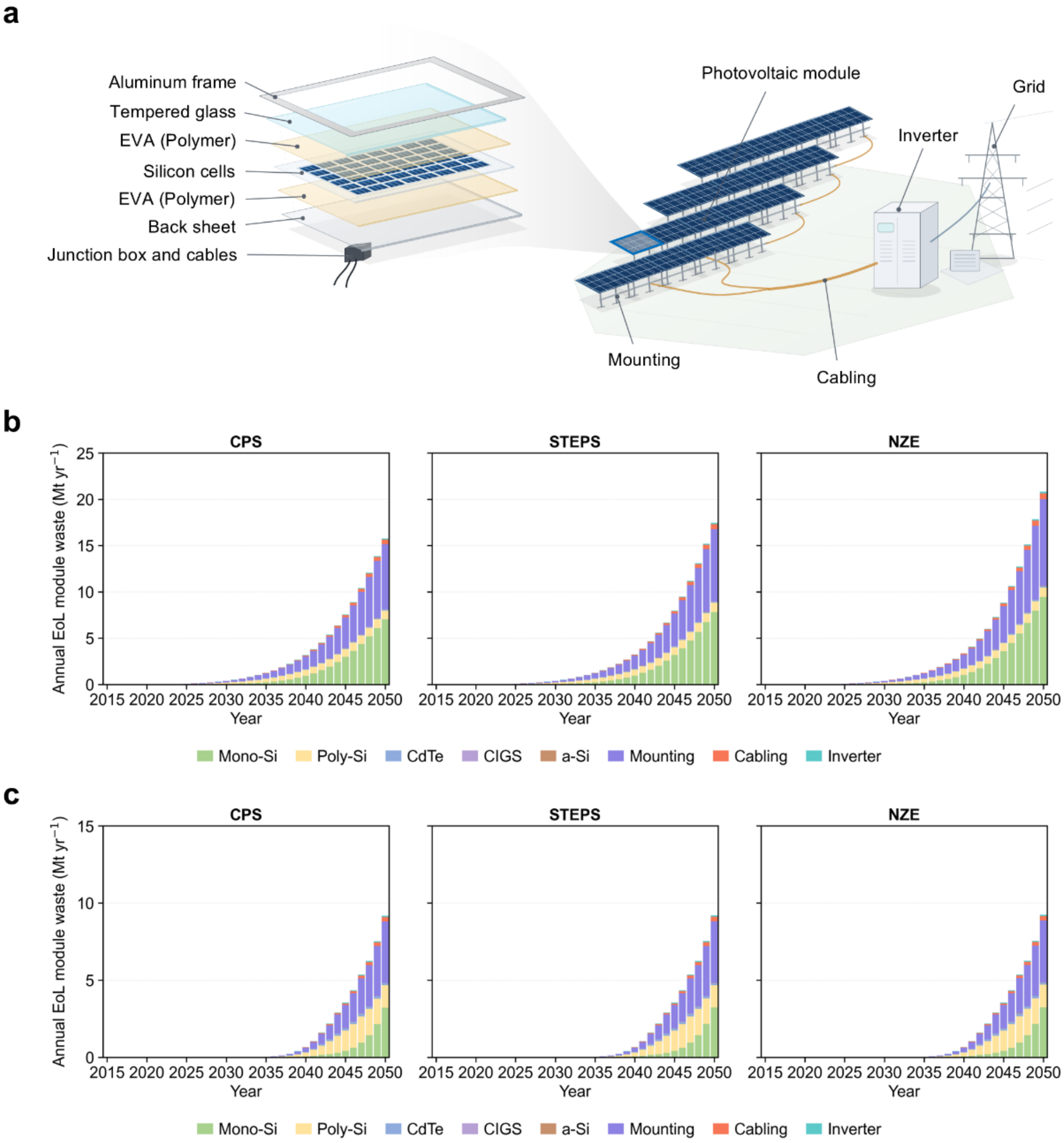

**Extended Data Fig. 6 | Projected end-of-life waste and material recovery potential from global utility-scale photovoltaics.** **a,** Schematic of a utility-scale PV system showing PV modules, balance-of-system (BoS) components, including mounting structures, cabling and inverter, and its connection to the electricity grid. The enlarged module view identifies its principal components. **b,c,** Modelled annual end-of-life (EoL) waste from photovoltaic modules and balance-of-system (BoS) components from 2015 to 2050 under the CPS, STEPS and NZE scenarios, assuming regular-loss (**b**) or terminal-loss (**c**) retirement profiles.

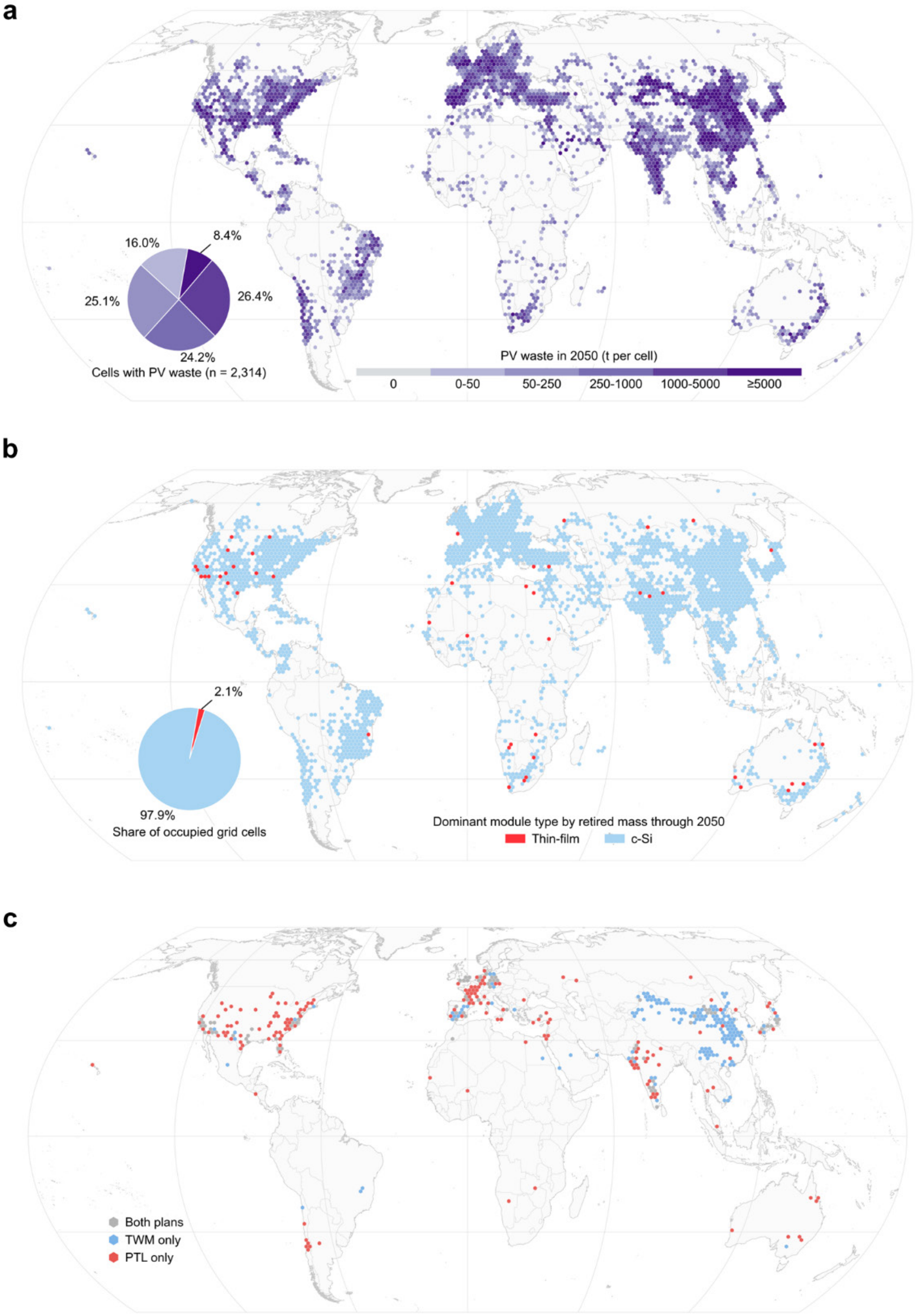

**Extended Data Fig. 7 | Global distribution of photovoltaic waste and priority areas for technology-specific module collection.** Projections are based on utility-scale PV plants mapped by 2025 under the early-loss scenario. **a**, Annual PV system waste generated in 2050 per equal-area hexagonal grid cell. **b**, Dominant module technology in each cell by cumulative retired module mass through 2050, distinguishing c-Si from thin-film technologies (CdTe, CIGS and a-Si). Insets in **a** and **b** show the proportions of grid cells in each category. **c**, Spatial overlap and differences between priority areas for CdTe and CIGS module collection identified using TWM and PTL strategies. Each strategy selects the top 10% of occupied cells. Grey, blue and red indicate cells selected by both strategies, TWM alone and PTL alone, respectively.

**Extended Data Table 1 | Comparison of global PV inventories and project trackers.** Compared with selected existing global inventories and project trackers, this study provides the only dataset that resolves PV module technology worldwide.

| Dataset | Primary unit | Spatial scope | Temporal coverage | PV module technology | Construction timing |
| --- | --- | --- | --- | --- | --- |
| Kruitwagen et al. 2021 | Vector boundaries | Global | Up to 2018 | No | All,<br>Start |
| Robinson et al. 2025 | Vector boundaries | Global | 2017-2024 | No | All,<br>Start and end |
| GEM Global Solar Tracker | Location only | Global | Up to 2026 | No | Partial,<br>end |
| TZ-SAM | Coarse range | Global | Up to 2026 | No | Partial,<br>Start and end |
| WRI Database | Location only | Global | Up to 2025 | No | Partial,<br>end |
| Chen et al. 2024 | Vector boundaries | China | 2010-2022 | No | All,<br>Start and end |
| Li et al. 2025 | Raster / mask | Global | 2019-2025 | No | No |
| USPVDB | Vector boundaries | USA | 1985-2025 | No | Partial,<br>end |
| Zeng et al. 2025 | Vector boundaries | Global | 2019-2025 | No | Partial,<br>Start and end |
| Hu et al. 2026 | Vector boundaries | China | Up to 2022 | No | No |
| Song et al. 2026 | Vector boundaries | Global | Up to 2024 | No | Partial,<br>Start and end |
| This study | Vector boundaries | Global | 1984-2025 | Yes | All<br>Start and end |